\documentclass[10pt,twocolumn,letterpaper]{article}

\usepackage[pagenumbers]{cvpr} %

\usepackage{xspace}
\usepackage{booktabs,multirow}
\usepackage{pifont}
\definecolor{cvprblue}{rgb}{0.21,0.49,0.74}
\usepackage[pagebackref,breaklinks,colorlinks,allcolors=cvprblue]{hyperref}

\def\confName{CVPR}
\def\confYear{2027}

\newcommand{\noseam}{NoSeam\xspace}
\newcommand{\supp}{the supplementary material}
\newcommand{\pmark}{$\circ$}
\newcommand{\ctrl}[1]{\textbf{\emph{#1}}}
\newcommand{\cmark}{\ding{51}}
\newcommand{\xmark}{\ding{55}}

\makeatletter
\newcommand{\NSmark}{\leavevmode\pdfsavepos\write\@auxout{\gdef\string\NSendpos{\thepage,\the\pdflastxpos,\the\pdflastypos}}}
\newcommand{\NSbibmark}{\pdfsavepos\write\@auxout{\gdef\string\NSbibpos{\thepage,\the\pdflastypos}}}
\makeatother

\newlength{\figHone}
\newlength{\figHtwo}
\newlength{\figHthree}

\newlength{\ethicsH}

\title{NoSeam: Exposing a Detection Gap in Whole-Frame Person Editing}

\author{
Yanan Wang$^{1,2*}$\quad
Tianyi Wang$^{3*}$\quad
Shengcai Liao$^{3}$\quad
Guangyi Liu$^{1,2}$\quad
Khaled Shuaib$^{3}$\quad
Xiaodan Liang$^{1,4}$\\[0.6em]
{\normalsize $^1$Mohamed bin Zayed University of Artificial Intelligence\quad
$^2$Institute of Foundation Models (IFM), MBZUAI}\\
{\normalsize $^3$United Arab Emirates University\quad
$^4$Sun Yat-sen University}\\
{\small $^*$Equal contribution}\\[0.6em]
{\small Project page: \href{https://yanan-wang-cs.github.io/NoSeam/}{\texttt{yanan-wang-cs.github.io/NoSeam}}\quad
Code: \href{https://github.com/Yanan-Wang-cs/NoSeam}{\texttt{github.com/Yanan-Wang-cs/NoSeam}}}\\
{\small Data: \href{https://huggingface.co/datasets/yananwang-MBZUAI/NoSeam}{\texttt{huggingface.co/datasets/yananwang-MBZUAI/NoSeam}}}
}

\begin{document}
\maketitle
\begin{abstract}
Existing face-forgery detection methods detect identity swaps in images or videos with a pipeline that a face or head is generated locally and pasted back into the real frame, leaving a compositing seam. However, recent editors such as VACE and UniVideo instead regenerate the whole frame, so no seam exists. As a result, whether detectors validated on paste-back forgeries can catch these edits is unknown, because no benchmark edits the same sources by both pipelines. To fill this gap, we propose NoSeam, where paste-back and whole-frame editors edit a common pool of source videos and reference identities, so sources, identities, encoding and real controls are shared across pipelines, and 29 detectors are scored against 10,051 real videos at 1\% false-positive rate. Under the new benchmark, we find that \textbf{detection transfers poorly}, because the four strongest paste-back detectors fall from 67.2\% recall to 21.9\% on whole-frame head swaps. %
In a study of interventions on fixed outputs, we identify two cues introduced by pasting: compositing boundaries and head blur. We find that restoring both raises the hardest whole-frame edits to paste-back-level AUC. One additional advantage of NoSeam is that, training on NoSeam raises Effort's recall on seven whole-frame editors absent from training from 35.8\% to 67.0\%, whereas GAN paste-back training alone lowers it. In summary, this work suggests that detector coverage must therefore be tested across editing pipelines, not only across methods, focusing particularly today's advanced whole-frame editors. The proposed NoSeam dataset and benchmark will be released for research use.

\end{abstract}

\section{Introduction}
\label{sec:intro}

\begin{figure}[t]
  \centering
  \includegraphics[width=\linewidth]{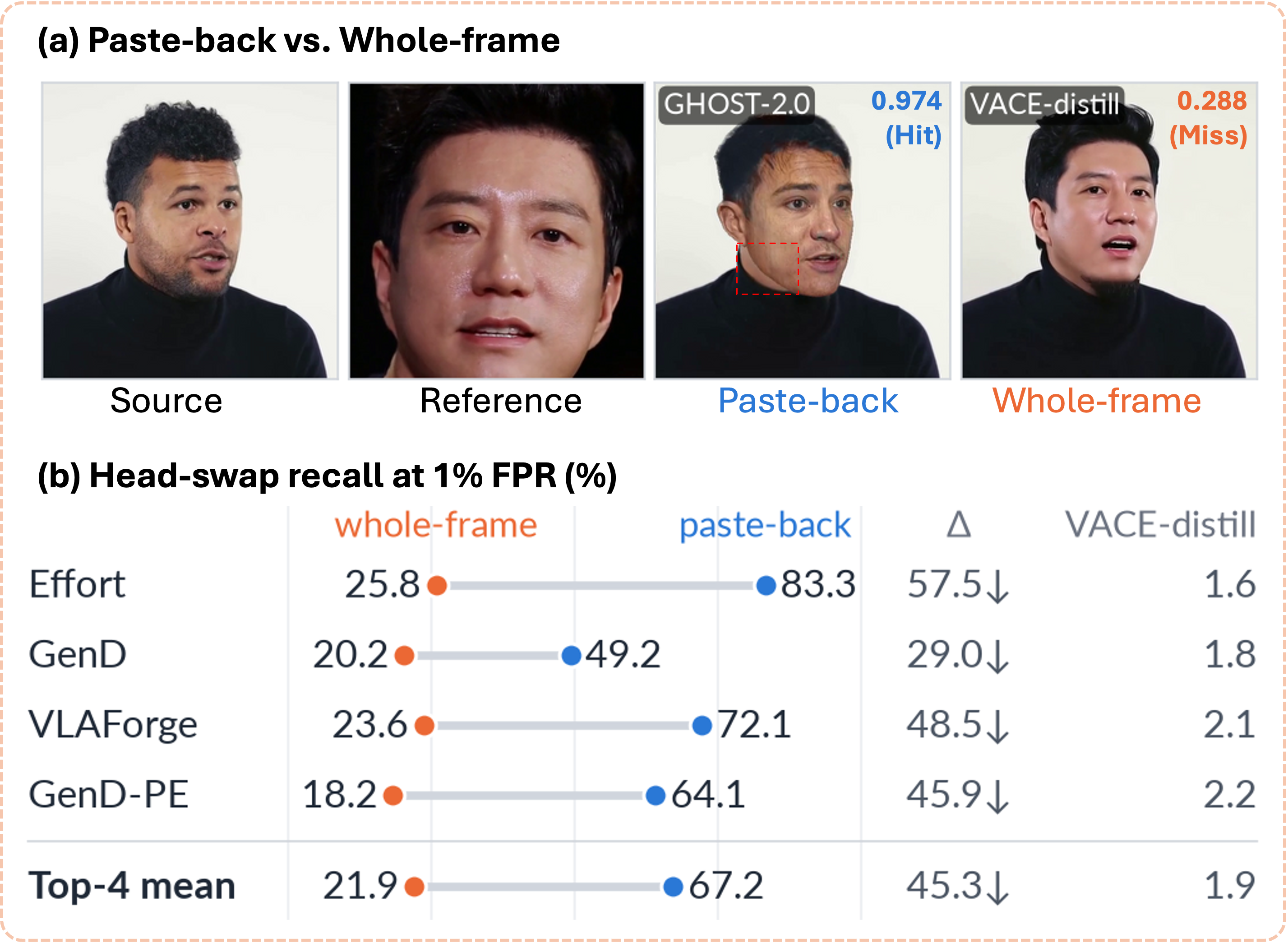}
   \caption{\textbf{The same edit by two pipelines, and one detector's verdict.} \textbf{(a)} The same source and reference edited by a paste-back (GHOST-2.0) and a whole-frame (VACE-distill) head swap, with the dashed box marking the compositing seam. Scores are Effort video-level fake scores, and Hit/Miss is relative to its threshold at 1\% false-positive rate (FPR). \textbf{(b)} Head-swap recall at 1\% FPR of the four detectors with the highest paste-back AUC over three paste-back and six whole-frame head-swap methods. $\Delta$ is the drop from paste-back to whole-frame, and the last column is VACE-distill alone.}
  \label{fig:teaser}
\end{figure}

Face-forgery benchmarks have made cross-method generalization the standard test of a deepfake detector. 
From FaceForensics++ (FF++)~\cite{rossler2019faceforensics++} and Celeb-DF~\cite{li2020celeb} to DF40~\cite{yan2024df40} and Celeb-DF++~\cite{li2025celebdfpp}, coverage has grown to dozens of swapping, reenactment, editing and synthesis methods, and recent benchmarks add generated face and person videos~\cite{zou2026multi,li2026fakei2v,shykula2026df26} and partial edits of real videos~\cite{liu2025fakeparts}. In nearly all of them, every identity swap is made the same way: a face or head is generated locally and composited into the real frame, which we call \emph{paste-back} and leaves a compositing seam around the pasted region.

The pipeline itself is now changing. Editors such as VACE~\cite{jiang2025vace}, UniVideo~\cite{wei2026univideo} and DirectSwap~\cite{wang2025directswap} condition a latent video model on a source video and a reference identity and regenerate every frame, so the identity changes while scene, motion and camera remain. We call this \emph{whole-frame} person editing: the intended change is local, but every pixel is generated, so no seam exists. Whether detectors validated on paste-back benchmarks catch such edits is an open question. 
One line of detectors relies explicitly on the pasting step~\cite{li2020face,shiohara2022detecting,zhao2021learning}, whereas the strongest current detectors adapt large vision models~\cite{yan2024orthogonal,yermakov2026deepfake} and learn their cues implicitly, so how much they depend on pasting is unknown.
In \cref{fig:teaser}, Effort~\cite{yan2024orthogonal}, among the strongest current detectors, flags a paste-back head swap and passes a whole-frame one of the same source and reference.

No existing benchmark can answer this question. 
As \cref{tab:benchmarks} summarizes, their identity swaps are almost all paste-back, and the ones that come closest hold whole-frame talking faces, reenactment, or fully generated videos, not identity edits of a real video, so a detector validated on them has never been scored on a whole-frame identity edit.

We build \noseam to answer it. Eight paste-back and eleven whole-frame methods edit a common pool of source videos toward common reference identities, with the same task, final encoding and real-video controls, 
and all scored against the same 10,051 real videos at 1\% false-positive rate (FPR), the operating point of a detector when real videos outnumber fakes. 
Each of its three parts answers one question. 
The main test set, built with the standard cross-identity protocol, asks \emph{whether} detection transfers between pipelines. The aligned set, built with a same-identity protocol, keeps each whole-frame output frame-aligned with its real video, so pasting cues can be added to or removed from fixed outputs to ask \emph{why} it does not. The identity-disjoint training split asks \emph{whether training can close} the gap on editors never seen. 

Our contributions are:
\begin{enumerate}
  \item \textbf{A benchmark that pairs editing pipelines.}
  To our knowledge, \noseam is the first benchmark that edits the same sources toward the same references by both pipelines, so detectors can be compared across pipelines rather than only across methods. It adds an aligned set for interventions, an identity-disjoint training split, 29 detectors and a human study.
  \item \textbf{The gap it reveals.}
  The four strongest paste-back detectors recall 67.2\% of paste-back head swaps at 1\% FPR but 21.9\% of whole-frame ones. Every strong detector weakens on whole-frame edits on average, the gap recurs for face, clothing and background, and viewers also struggle to spot the edits that detectors miss.
  
  \item \textbf{What causes the gap.}
  The missing seam, the expected cause, explains only part of it. On the hardest editor's fixed outputs, reinstating pasting's boundary and head blur restores paste-back-level AUC, yet paste-back forgeries stay detectable without them and DreamID-V~\cite{guo2026dreamid} is detected without either.
  \item \textbf{What narrows it.}
  Training on \noseam raises Effort's recall on seven unseen whole-frame editors from 35.8\% to 67.0\%, whereas GAN paste-back training on the same identities lowers it, and ablations show that the generated content, not the missing seam, carries the transfer.
\end{enumerate}

\section{Related Work}
\label{sec:related}

\paragraph{Reference-guided person editing.}
Most face- and head-swap methods generate a local face or head region by a GAN~\cite{chen2020simswap, groshev2022ghost,liu2023fine} or a diffusion model~\cite{zhao2023diffswap,baliah2025realistic} and blend it into the source frame. Recent video editors instead condition a latent video model on the source video and a reference identity and regenerate the whole frame~\cite{jiang2025vace,wei2026univideo,wang2025directswap}, and image editors such as OmniGen2~\cite{wu2026omnigen2} do so for single images. 
HeadSwapBench~\cite{wang2025directswap} compares head-swap editors on shared inputs for editing quality and supplies the sources for our aligned set.

\paragraph{Face-forgery detection.}
Early detectors learn spatial or frequency artifacts with CNNs~\cite{rossler2019faceforensics++,liu2021spatial, qian2020thinking}.
A second line targets the inconsistencies that local manipulation introduces~\cite{li2019exposing}: Face X-ray~\cite{li2020face} predicts blending boundaries, SBI~\cite{shiohara2022detecting} synthesizes self-blended training images, and PCL~\cite{zhao2021learning} learns source-feature consistency, but such detectors generalize poorly to forgeries made without blending~\cite{yan2024df40}.
Recent detectors adapt large vision models such as CLIP~\cite{radford2021learning} for cross-dataset generalization~\cite{yan2024orthogonal,yermakov2026deepfake, cui2025forensics}. Identity-based detectors~\cite{cozzolino2021id, cozzolino2023audio} compare a video against reference footage of the claimed person.

\paragraph{Generated-content detection.}
General-purpose detectors train CNN classifiers~\cite{wang2020cnn}, build on CLIP features~\cite{ojha2023towards,liu2024forgery}, or target local generation traces~\cite{tan2024rethinking} and reconstruction discrepancies~\cite{wang2023dire,ricker2024aeroblade}. Video-level detectors add cross-frame information~\cite{chen2026demamba,bai2024ai,song2024learning}. Prior studies show that such detectors can exploit compression, resolution and content biases~\cite{grommelt2024fake,sundara2025aligned}, which motivates \noseam's common sources, standardized final encoding, and interventions on fixed outputs. 

\paragraph{Benchmarks.}
FaceForensics++~\cite{rossler2019faceforensics++}, Celeb-DF~\cite{li2020celeb}, Celeb-DF++~\cite{li2025celebdfpp} and DF40~\cite{yan2024df40} broaden manipulation coverage and quality.
FaceVid-Forensics-100K~\cite{zou2026multi}, FakeI2V-Bench~\cite{li2026fakei2v}, DF26~\cite{shykula2026df26} and SynthForensics~\cite{leotta2026synthforensics} add generated face, person and general videos, and FakePartsBench~\cite{liu2025fakeparts} adds partial edits of real videos.
DiFF~\cite{cheng2024diffusion} and DiffusionFace~\cite{chen2024diffusionface} are image-only, and Deepfake-Eval-2024~\cite{chandra2025deepfake} collects in-the-wild deepfakes of undocumented provenance. Closest to our contrast, TGIF~\cite{mareen2024tgif} compares spliced and fully regenerated versions of the same inpainted images, but for object edits in still images. As \cref{tab:benchmarks} shows, no forgery-detection benchmark compares paste-back and whole-frame identity edits of the same source videos toward the same references, which \noseam provides together with fixed-output interventions and low-FPR evaluation.

\begin{table}[t]
  \centering
  \caption{Related benchmarks. Size is real\,/\,fake videos without image cells, or $^\dagger$images, -- if not reported. \textbf{Meth.}: methods or configurations. \textbf{Edit}: includes edits of real media. \textbf{WF}: whole-frame regeneration of real media, \cmark\ for identity edits of videos and \pmark\ for other edits or still images. \textbf{Pair}: paste-back and whole-frame identity edits of the same source and reference. \textbf{Body}: edits beyond the face. \noseam: 21 generators over all sets.}

  \label{tab:benchmarks}
  \resizebox{\linewidth}{!}{%
  \begin{tabular}{@{}lcrrcccc@{}}
    \toprule
    Benchmark & Target & Size & Meth. & Edit & WF & Pair & Body \\
    \midrule
    FF++~\cite{rossler2019faceforensics++}            & Face forgery       & 1.0k\,/\,4.0k   & 4        & \cmark & \xmark & \xmark & \xmark \\
    Celeb-DF~\cite{li2020celeb}        & Face swap          & 0.6k\,/\,5.6k   & 1        & \cmark & \xmark & \xmark & \xmark \\
    DF40~\cite{yan2024df40}               & Face forgery       & --\,/\,0.1M+      & 40       & \cmark & \pmark & \xmark & \xmark \\
    Celeb-DF++~\cite{li2025celebdfpp}      & Face forgery       & 0.6k\,/\,53.2k  & 22       & \cmark & \pmark & \xmark & \xmark \\
    FaceVid-100K~\cite{zou2026multi}   & Face video gen.    & 21.1k\,/\,78.9k & 33       & \cmark & \pmark & \xmark & \xmark \\
    FakeI2V-Bench~\cite{li2026fakei2v}   & Face video gen.    & 25.1k\,/\,72.5k & --       & \cmark & \xmark & \xmark & \xmark \\
    DF26~\cite{shykula2026df26}               & Gen.\ person video & 0.3k\,/\,2.4k   & 7        & \xmark & \xmark & \xmark & \xmark \\
    FakePartsBench~\cite{liu2025fakeparts} & Partial video edit & 17.3k\,/\,64.3k & $\sim$20 & \cmark & \pmark & \xmark & \cmark \\
    DiFF~\cite{cheng2024diffusion}         & Diffusion face     & 23.7k\,/\,537k$^\dagger$ & 13 & \cmark & \pmark & \xmark & \xmark \\
    DiffusionFace~\cite{chen2024diffusionface} & Diffusion face & 30k\,/\,600k$^\dagger$  & 11 & \cmark & \pmark & \xmark & \xmark \\

    \midrule
\textbf{\noseam (ours)} & Person edit        & 12.7k\,/\,54.8k & 21       & \cmark & \cmark & \cmark & \cmark \\    \bottomrule
  \end{tabular}}
\end{table}

\section{The \texorpdfstring{\noseam}{NoSeam} Benchmark}
\label{sec:benchmark}

\begin{figure*}[t]
  \centering
  \includegraphics[width=\linewidth]{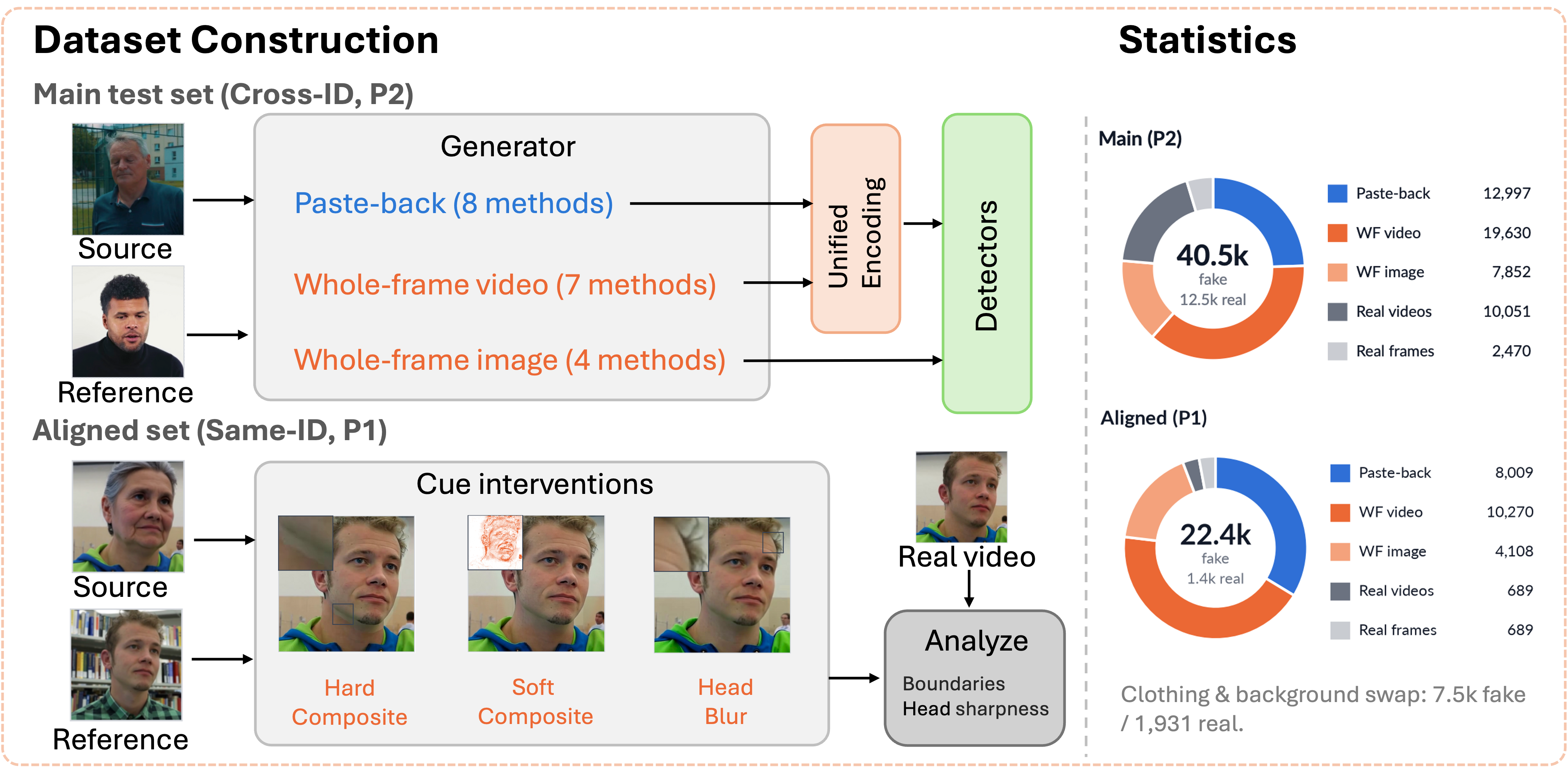}
  \caption{\textbf{Overview of \noseam.} \textbf{Main test set (P2):} each source is edited toward a different identity by both pipelines; all videos are re-encoded. \textbf{Aligned set (P1):} the source is the real video with another person's head, and the reference is the original person, so each output is frame-aligned with the real video. Interventions change one property of a fixed output: a hard composite adds a seam, a soft composite restores the background with a feathered edge, and head blur lowers sharpness. \textbf{Statistics:} samples per set, image cells included (WF: whole-frame).}
  \label{fig:overview}
\end{figure*}

As shown in \cref{fig:overview}, \noseam varies the generation pipeline while source content, target identity, task, final encoding and real-video controls stay fixed. The two pipelines necessarily use different generators, which \cref{sec:evidence} addresses by intervening on fixed outputs.

\subsection{Whole-frame person editing}
\label{sec:definition}
To compare editing pipelines, we separate the intended manipulation from how its pixels are generated. Let $x$ be a real source video and $r$ a reference identity. An editor $E$ produces $y = E(x, r)$, with the intended change confined to one person. 
We classify editors by their generation stage. A \emph{paste-back} method generates only a local region, a face or a head, and keeps the rest of $x$ by compositing in pixel or latent space. A \emph{whole-frame} editor generates every frame as a whole, conditioned on $x$ and $r$, so the content outside the edited region is regenerated too. 
Compositing is recorded as a separate attribute. A whole-frame output that is afterwards pasted back onto the real video, as DirectSwap's background preservation does, still counts as whole-frame, because compositing can be added or removed afterwards whereas the generated content cannot.

\subsection{Design principles}
\label{sec:controls}
Four controls make the comparison interpretable.
\ctrl{Matched inputs:} both pipelines edit the same task (\emph{face swap}: the inner face; \emph{head swap}: the whole head with hair) from a common pool of source videos and reference identities and are scored against the same real videos.
\ctrl{Encoding:} because an extra encode applied only to fakes markedly changes AUC, every real and fake video is re-encoded once (libx264, CRF~17), which equalizes the final encoding step but not the compression history before it.
\ctrl{Failed edits:} clips in which a paste-back tool left a frame unchanged (\eg after a face-detection failure) contain real frames and are dropped, as are a further 0.43\% that edited nobody or the wrong person. 
Whole-frame outputs are generated even when identity transfer fails, so they are kept and their cells measure attempted edits. Excluding these failed transfers raises whole-frame head-swap recall by only 2.7 points.
\ctrl{Identity leakage:} no test identity appears in DirectSwap's~\cite{wang2025directswap} training data or in Celeb-DF~\cite{li2020celeb}, FF++~\cite{rossler2019faceforensics++} or DF26~\cite{shykula2026df26}. Overlaps were found by face embedding and removed with all their clips. 

\subsection{Data}
\label{sec:data}
\textbf{Main test set (cross-ID, P2).} As in existing face-swap benchmarks, the input is a real video and the reference is a different person.
The core pool, cut from VFHQ~\cite{xie2022vfhq} at $512^2$, covers 494 identities: 396 supply source clips (up to five per identity) and references, and 98 supply real videos only. Real controls are these 2,470 core clips plus 7,581 additional real videos, 10,051 videos of 6,825 identities in all. We count \emph{methods} and \emph{cells} separately: a method is one editor in one configuration (DirectSwap with and without background preservation are two methods), and a cell is one method in one task. The set has 19 methods (8 paste-back, 7 whole-frame video, 4 whole-frame image editors) in 22 cells, because VACE-distill (VACE-14B~\cite{jiang2025vace} with a six-step distillation LoRA), JoyAI~\cite{xiao2026joyai} and Loom~\cite{wu2026loomvideo} run in both head- and face-swap mode. Loom, JoyAI and the image editors run with RefGAP reference guidance~\cite{wang2026mind}, without which they often leave the source identity in place. Image editors are applied to the middle frame.

\textbf{Aligned set (same-ID, P1).} It uses the same-ID protocol of HeadSwapBench~\cite{wang2025directswap}: the input is a video whose head was already replaced by VACE inpainting, and the reference is the person originally in the video, so every editor restores that identity and each output aligns frame by frame with the real video. Because the P1 input is itself generated, P1 paste-back cells are not compared with P2 ones and serve only as the paste-back reference for the interventions of \cref{sec:evidence}. After removing two identities that overlap public benchmarks, each whole-frame cell has 1,027 samples, scored against 689 real videos of 102 identities.

\textbf{Clothing and background swap.} To test whether the gap extends beyond the face, we edit a person's clothing or the scene behind them with three video backbones (VACE-1.3B, Loom, JoyAI) and three image editors (Klein~\cite{flux-2-2025}, OmniGen2~\cite{wu2026omnigen2}, Qwen-Image-Edit~\citep{qwenimageedit2509}). Each generation is kept as is (whole-frame) and also hard-composited onto its source, so the two versions differ only in how the edit is composited. Background swap adds 298 classically composited videos. These tasks are scored by generated-content detectors on full frames against same-source real videos and are not used for training. Sec.~A of \supp{} gives the inventory, sources and generation settings.

\subsection{Evaluation protocol}
\label{sec:protocol}
\paragraph{Detectors.}
We evaluate 29 detectors with official weights, each on its native input: 17 face-forgery detectors~\cite{rossler2019faceforensics++,tan2019efficientnet,liu2021spatial,luo2021generalizing,qian2020thinking,cao2022end,ni2022core,shiohara2022detecting,nguyen2024laa,nguyen2024fakeformer,cui2025forensics,yan2024orthogonal,zhu2026unleashing,yermakov2026deepfake,wang2023altfreezing,han2025towards} score face crops and 12 generated-content detectors~\cite{ojha2023towards,liu2024forgery,tan2024rethinking,ricker2024aeroblade,chen2024drct,bai2024ai,zheng2025d3,song2024learning} score full frames. Detectors that share a backbone and training recipe form a \emph{family}, the unit of the regression interval in \cref{sec:gap-detectors}. 
Image cells use the 21 frame-level detectors. For face crops, we fix one box per clip on the real video and reuse it for every forgery, so real and fake are cropped identically and the whole head stays in view, and keep 8 frames per clip. This pipeline reproduces GenD-PE's~\cite{yermakov2026deepfake} reported 95.8 AUC on Celeb-DF v2, and GenD-PE scores the same AUC on DF40~\cite{yan2024df40} face swaps as on \noseam paste-back forgeries (0.974), so the crops add little difficulty. Sec.~B of \supp{} lists the panel and families and details the cropping.

\paragraph{Metrics and threshold.}
We report video-level AUC and recall at 1\% FPR. AUC averages over operating points too permissive for this regime and can rank detectors opposite to recall. Each detector's threshold is the 99th percentile of its scores on the set's real videos, shared across cells with the same temporal protocol. Intervals are 95\% identity-level bootstrap intervals. With only 689 real videos by design, the aligned set's 1\% FPR threshold is imprecise, with a realized-FPR interval 8.7 points wide against 0.43 on the main set, so its recall is reported as direction only, and intervention conclusions rest on threshold-free AUC with paired intervals.

Group scores are averaged over detectors within each method, then over methods. We summarize with the four detectors of highest mean paste-back AUC (Effort, GenD, VLAForge~\cite{zhu2026unleashing}, GenD-PE; \emph{Top-4}), chosen on paste-back results only, and check every conclusion on the full panel.

\section{A Detection Gap Across Editing Pipelines}
\label{sec:gap}

\begin{table}[t]
  \centering
   \caption{Main set, Top-4 and panel-mean AUC / recall in \% at 1\% FPR. Group rows average over methods. Without DirectSwap bg-keep, which shares DirectSwap's generator, the whole-frame head-swap row is .787 / 22.}
  \label{tab:headline}
  \small\setlength{\tabcolsep}{4pt}\renewcommand{\arraystretch}{0.95}
  \begin{tabular}{@{}llcc@{}}
    \toprule
    Method & Task & Top-4 & Panel mean \\
    \midrule
    \multicolumn{4}{@{}l}{\textit{Paste-back (8 methods)}} \\
    GHOST-2.0 & Head & .986 / 77 & .657 / 20 \\
    HeadSwap & Head & .972 / 65 & .673 / 20 \\
    REFace & Head & .968 / 60 & .630 / 16 \\
    InSwapper & Face & .961 / 60 & .676 / 14 \\
    SimSwap & Face & .975 / 74 & .669 / 17 \\
    E4S & Face & .994 / 92 & .680 / 23 \\
    IP-Adapter & Face & .943 / 40 & .660 / 13 \\
    DiffSwap & Face & .986 / 73 & .680 / 17 \\
    \midrule
    \multicolumn{4}{@{}l}{\textit{Whole-frame video (7 methods, 10 cells)}} \\
    VACE-distill & Head & .591 / \phantom{0}2 & .524 / \phantom{0}2 \\
    UniVideo & Head & .642 / \phantom{0}7 & .579 / \phantom{0}3 \\
    DirectSwap & Head & .824 / 19 & .634 / \phantom{0}6 \\
    DirectSwap bg-keep & Head & .831 / 19 & .635 / \phantom{0}7 \\
    JoyAI & Head & .942 / 36 & .720 / 12 \\
    Loom & Head & .938 / 48 & .678 / 12 \\
    DreamID-V & Face & .973 / 69 & .759 / 24 \\
    VACE-distill & Face & .633 / \phantom{0}3 & .542 / \phantom{0}2 \\
    JoyAI & Face & .946 / 46 & .724 / 14 \\
    Loom & Face & .937 / 47 & .675 / 12 \\
    \midrule
    \multicolumn{4}{@{}l}{\textit{Whole-frame image (4 methods)}} \\
    Klein & Head & .771 / 17 & .670 / \phantom{0}9 \\
    OmniGen2 & Head & .926 / 51 & .816 / 28 \\
    Qwen-Image-Edit & Head & .909 / 46 & .849 / 27 \\
    Qwen-Image-2.1 & Head & .662 / \phantom{0}5 & .505 / \phantom{0}4 \\
    \midrule
    Head swap & Paste-back & .975 / 67.2 & .653 / 18.7 \\
    Head swap & Whole-frame & .795 / 21.9 & .628 / \phantom{0}7.0 \\
    Face swap & Paste-back & .972 / 67.7 & .673 / 16.8 \\
    Face swap & Whole-frame & .872 / 41.4 & .675 / 13.0 \\
    \bottomrule
  \end{tabular}
\end{table}

\begin{figure}[t]
  \centering
  \includegraphics[width=\linewidth]{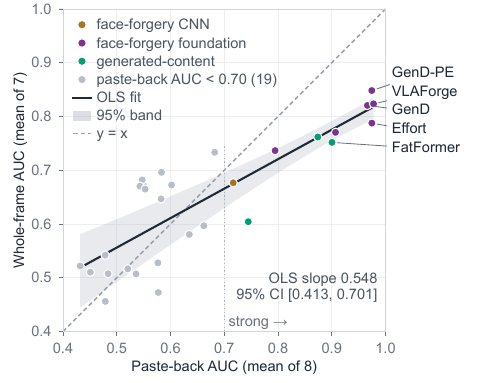}
   \caption{Whole-frame against paste-back AUC for the 29 detectors, as descriptive means over the 8 paste-back and 7 whole-frame video methods. Every strong detector lies below $y=x$.}
  \label{fig:gap}
\end{figure}

Strong paste-back detection does not transfer to whole-frame edits of the same task. 
As shown in \cref{tab:headline}, on the same task, source videos and reference identities, the four strongest paste-back detectors lose two-thirds of their recall: Top-4 recall at 1\% FPR falls from 67.2\% [64.6, 69.7] to 21.9\% [20.4, 23.9] on head swapping, a drop of 45.3 points [43.5, 46.8], and to 2\% on the hardest editor, VACE-distill. Paste-back cells keep only successfully edited clips; on the clips shared by all head-swap methods the drop is 43.6 points [41.8, 45.3]. Sec.~B of \supp{} reports every detector on every cell.

\subsection{The gap holds for every strong detector}
\label{sec:gap-detectors}
\Cref{fig:gap} plots one point per detector and shows that the gap is a property of the panel, not of the four selected detectors. Every detector with paste-back AUC $\ge 0.70$, which we call strong, lies below $y = x$, the Top-4 by 0.13--0.19 AUC, and the twelve detectors above the diagonal are all weak. The same four also have the highest whole-frame AUC, 0.79--0.85 against 0.77 for the next detector, so the result does not depend on selecting them by paste-back AUC. A regression of whole-frame on paste-back AUC has slope 0.548 with a family-bootstrap 95\% CI of [0.413, 0.701], and stays below one under every estimator and on the aligned set.

The gap is not confined to face crops either. FatFormer, the strongest of the twelve full-frame generated-content detectors, drops from 0.965 AUC and 85.2\% recall on paste-back head swaps to 0.742 and 26.6\% on whole-frame ones.

\subsection{The gap depends on the editor}
\label{sec:gap-editor}
\Cref{tab:headline} shows that whole-frame editors differ widely in detectability. VACE-distill and UniVideo are rarely detected at 1\% FPR, JoyAI and Loom are caught far more often, and DreamID-V~\cite{guo2026dreamid} is caught as often as paste-back forgeries. Every method below 20\% recall is whole-frame, yet whole-frame methods span almost the entire range, a first sign that the missing seam alone does not explain the gap. Because an adversary chooses the editor, what matters is the least detectable one, not the average.

\subsection{The gap extends beyond head swaps}
\label{sec:gap-other}
Face swapping shows the same direction with a smaller gap: Top-4 recall is 67.7\% on paste-back against 41.4\% on whole-frame edits, with VACE-distill again nearly undetected and DreamID-V matching paste-back. Whole-frame image edits have no paste-back counterpart, so they measure coverage rather than a gap: Top-4 recall ranges from 5\% (Qwen-Image-2.1) to 51\% (OmniGen2).

\paragraph{Clothing and background swap.}\label{sec:generic}
The gap is not specific to identity edits. The same video and image backbones edit clothing or backgrounds, and each generation is evaluated both as is and hard-composited into its source, that is, pasted back with a hard edge. For the strongest generated-content detector, FatFormer, removing the composite lowers recall from 69\% to 32\% on clothing and from 58\% to 44\% on backgrounds, and no detector exceeds 45\% task-level recall on whole-frame edits of either task. Coverage is pipeline-specific in both directions: the video-level detectors AIGVDet and MM-Det, weak on paste-back, catch whole-frame clothing video more often, consistent with their training on fully generated videos.

\subsection{Viewers do not fill the gap}
\label{sec:human}
The whole-frame edits that detectors miss also pass human inspection. We asked 21 viewers to rate 120 test videos and 30 images each on a four-level real-to-fake scale, and compute human and detector AUC on the same items. As shown in \cref{tab:human}, on the whole-frame head swaps that are hardest for detectors, human AUC is 0.67, against 0.99 on paste-back head swaps; viewers rated 33\% of these edits fake, and 7--13\% of real videos. 
On whole-frame face swaps, viewers reach 0.62 against 0.90 for paste-back, and detectors lead viewers. 
In the background task, where the same backbones produce both versions, human AUC is 0.96 on hard composites against 0.73 on whole-frame edits. Sec.~C of \supp{} describes the study protocol and per-method results.

\begin{table}
  \centering
    \caption{Human judgments on the items scored by detectors. HC: hard composite of the same whole-frame generation. Fake: fraction of fake items rated probably or definitely fake. Human: AUC averaged over viewers, with 95\% CI from resampling viewers and items. Det.: AUC of the Top-4 ensemble, or of FatFormer for background and clothing, on the same items.}

  \label{tab:human}
  \small\setlength{\tabcolsep}{4pt}
  \begin{tabular}{@{}lccc@{}}
    \toprule
    \multirow{2}{*}{Edit} & \multirow{2}{*}{Fake} & \multicolumn{2}{c}{AUC} \\
    \cmidrule(l){3-4}
    & & Human [95\% CI] & Det. \\
    \midrule
    Head PB                      & 1.00 & .99 [.98, 1.00] & .97 \\
    Head WF (JoyAI, Loom)        & .76  & .88 [.81, .95]  & .98 \\
    Head WF (UniVideo, VACE-d.)  & .33  & .67 [.57, .77]  & .67 \\
    Face PB                      & .76  & .90 [.81, .97]  & 1.00 \\
    Face WF (DreamID-V, VACE-d.) & .27  & .62 [.52, .73]  & .78 \\
    \midrule
    Background HC                & .94  & .96 [.88, 1.00] & .96 \\
    Background WF                & .45  & .73 [.58, .88]  & .63 \\
    Clothing HC                  & .47  & .70 [.58, .83]  & .86 \\
    Clothing WF                  & .44  & .68 [.58, .79]  & .73 \\
    \midrule
    Image head WF (4 editors)    & .36  & .68 [.56, .79]  & .94 \\
    \bottomrule
  \end{tabular}
\end{table}

\section{Cues Behind the Gap}
\label{sec:evidence}

\begin{figure*}[t]
  \centering
  \includegraphics[width=\linewidth]{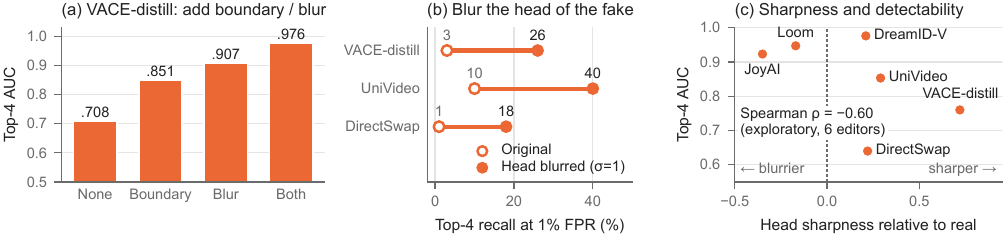}
    \caption{Interventions on fixed generated outputs of the aligned set, scored by the Top-4 detectors.
    \textbf{(a)} Adding a hard boundary or head blur to the same VACE-distill outputs.
    \textbf{(b)} Blurring only the head in VACE-distill, UniVideo and DirectSwap outputs raises recall.
    \textbf{(c)} Head sharpness relative to the paired real video vs.\ AUC for six whole-frame editors, on a 213-clip subset.}
  \label{fig:evidence}
\end{figure*}

\begin{table}[t]
  \centering
    \caption{Same output, different composite, on the aligned set with 1,027 clips per editor. Top-4 AUC of the unmodified whole-frame output and its change under each operation, with 95\% identity-bootstrap intervals. Hard and soft composites put the generated head, within the head mask dilated by 9\,px, back onto the real video with a hard or a $\sigma{=}8$\,px feathered edge. Both is hard composite plus head blur. Real videos receive the same re-encoding.}
  \label{tab:seam}
  \small\setlength{\tabcolsep}{4pt}
  \resizebox{\linewidth}{!}{%
  \begin{tabular}{@{}lccc@{}}
    \toprule
    & VACE-distill & UniVideo & DirectSwap \\
    \midrule
    Unmodified output (AUC)  & .708 & .827 & .620 \\
    \midrule
    Hard composite           & +.142 [.10, .19] & +.143 [.11, .18] & +.181 [.15, .21] \\
    Soft composite           & +.037 [.02, .05] & +.091 [.07, .12] & +.087 [.06, .12] \\
    Head blur ($\sigma{=}1$) & +.199 [.15, .25] & +.118 [.09, .14] & +.272 [.24, .31] \\
    Both                     & +.267 [.20, .33] & +.166 [.13, .21] & +.347 [.31, .38] \\
    \bottomrule
  \end{tabular}}
\end{table}

Pasting contributes two cues, an abrupt boundary at the region edge and a head blurrier than its surroundings; each raises detection on fixed whole-frame outputs, blur more than boundary for two of the three editors, and together they bring all three to paste-back-level AUC. Because a whole-frame editor changes several signals at once, we start from the same generated output on the aligned set, whose same-identity protocol keeps every output frame-aligned with its real video, and vary one property at a time. The aligned set ranks the three editors differently from the main set, but each effect is a paired difference on the same outputs, and the blur effect replicates on the main set (Secs.~B to D of \supp).

\paragraph{Boundaries.}
\label{sec:evidence-boundary}
The edge itself is a cue.
As shown in \cref{tab:seam}, a hard composite of fixed whole-frame outputs onto the real video raises Top-4 AUC by 0.14--0.18 for all three editors, and a soft composite, which restores the same real pixels under the same mask but feathers the edge, by only 0.04--0.09. 
All ten detectors with paste-back AUC $\ge 0.70$ gain from a hard composite on each of the three editors. DirectSwap's background preservation restores only background far from the head with a soft edge, which adds neither cue and explains why its cell matches plain DirectSwap in \cref{tab:headline}.

\paragraph{Head sharpness.}
\label{sec:evidence-sharpness}
Blur is the stronger cue for VACE-distill and DirectSwap, and what detectors respond to is a head that is blurrier than its surroundings. 
\Cref{fig:evidence}c shows an exploratory association between head sharpness and detectability across six whole-frame editors. In log Laplacian-variance ratio to the real video, the three least detectable editors render heads sharper by +0.22 to +0.72, JoyAI and Loom blurrier at $-$0.35 and $-$0.17, and paste-back methods blurrier still at $-$0.92 and $-$0.72. Blurring only the head of these three editors' outputs with $\sigma = 1$, which matches the blur of paste-back outputs, raises Top-4 AUC by 0.12--0.27, and \cref{fig:evidence}b illustrates the direction in recall at 1\% FPR, which rises from 3\% to 26\% for VACE-distill, 10\% to 40\% for UniVideo and 1\% to 18\% for DirectSwap. A head-only low-pass removing the same top-band energy recovers only a fifth to a quarter of this gain, so the cue spans mid frequencies. The cue is the head relative to its surroundings: blurring only the head of a real video raises its Top-4 fake score by 0.22, whereas blurring the entire frame, which leaves no mismatch, raises it by 0.06.

\paragraph{Boundary $\times$ blur.}
\label{sec:evidence-2x2}
As shown in \cref{fig:evidence}a, the two cues together reach the paste-back level: on VACE-distill, a hard boundary raises Top-4 AUC from 0.708 to 0.851, head blur to 0.907, and both to 0.976. With both cues all three editors reach 0.97--0.99 AUC and 44--71\% recall, comparable to the paste-back references InSwapper (0.984, 63\%) and GHOST-2.0 (0.953, 38\%).

\paragraph{Why the cues are not the whole gap.}
\label{sec:evidence-dreamid}
The two cues are sufficient but not necessary. Removing both from paste-back outputs leaves them detectable, at Top-4 AUC 0.971 for InSwapper and 0.954 for GHOST-2.0, and DreamID-V is detected without either. It is whole-frame, so it has no boundary. Its head is as sharp relative to the real video as DirectSwap's, +0.21 against +0.22, and it keeps no more background than VACE-distill, with 35\% against 32\% of outside-head pixels within $\pm3$ of the real video. Yet it reaches 0.976 AUC, as reliable as paste-back forgeries and far above both. Nor is it visibly flawed, with a human AUC of 0.66, and what its detection rests on remains open: region replacement, decoder and temporal measures do not explain it. Part of the gap therefore lies in what the pipeline generates, not in the seam alone, which predicts that paste-back training data by itself will not close it. \Cref{sec:training} tests this.

\section{Pipeline Coverage in Training}
\label{sec:training}
\begin{table}[t]
  \centering
    \caption{Training on \noseam. Recall in \% at 1\% FPR on the main test set, zero-shot $\to$ fine-tuned, averaged over the methods of each group of \cref{tab:headline}. Unseen: the seven whole-frame methods absent from training, namely UniVideo, Loom, DreamID-V and the four image editors. FA: Forensics Adapter. $^\ddagger$Video only.}
  \label{tab:training}
  \small\setlength{\tabcolsep}{3pt}
  \resizebox{\linewidth}{!}{%
  \begin{tabular}{@{}lccc@{}}
    \toprule
    Detector & Whole-frame video (7) & Paste-back (8) & Unseen (7) \\
    \midrule
    Effort~\cite{yan2024orthogonal}  & 31.2 $\to$ \textbf{80.4} & 77.9 $\to$ 87.8 & 35.8 $\to$ \textbf{67.0} \\
    GenD-PE~\cite{yermakov2026deepfake} & 28.5 $\to$ 74.6 & 64.8 $\to$ \textbf{88.2} & 40.3 $\to$ 57.3 \\
    FA~\cite{cui2025forensics}        & 16.8 $\to$ 38.3 & 41.8 $\to$ 60.2 & 20.0 $\to$ 29.5 \\
    SBI~\cite{shiohara2022detecting}     & \phantom{0}6.4 $\to$ 44.7 & \phantom{0}9.7 $\to$ 50.7 & 10.0 $\to$ 32.5 \\
    DFD-FCG~\cite{han2025towards} & 10.0 $\to$ 30.5 & 20.2 $\to$ 51.0 & 14.8 $\to$ 30.8$^\ddagger$ \\
    NPR~\cite{tan2024rethinking}      & \phantom{0}0.1 $\to$ 33.8 & \phantom{0}0.1 $\to$ 14.5 & \phantom{0}0.3 $\to$ 14.9 \\
    \bottomrule
  \end{tabular}
  }
\end{table}

\begin{table}[t]
  \centering
  \caption{Training-data ablation for Effort, recall in \% at 1\% FPR.
  GAN PB: InSwapper and GHOST-2.0. Diffusion hard comp.\ and raw: DirectSwap and VACE-14B outputs, hard-composited onto the real video or left as generated. Unseen (7): the unseen whole-frame methods of \cref{tab:training}. Unseen PB: IP-Adapter, HeadSwap, DiffSwap and REFace, absent from all training data. Replay: FF++ mixed in to limit forgetting. $^\ast$In-domain, so not comparable.}

  \label{tab:ablation}
  \small\setlength{\tabcolsep}{3pt}
  \resizebox{\linewidth}{!}{%
  \begin{tabular}{@{}p{0.46\linewidth}rrrr@{}}
    \toprule
    Training data & Whole-frame & Unseen (7) & Unseen PB & DF40 FS \\
    \midrule
    Zero-shot                         & 31.2 & 35.8 & 73.8 & 67.9 \\
    DF40 (30 methods)                 & \phantom{0}8.4 & \phantom{0}8.1 & 13.7 & --$^\ast$ \\
    GAN PB only               & 20.1 & 27.7 & 55.8 & 61.5 \\
    GAN PB + diffusion hard comp. & 59.7 & 50.5 & 66.7 & 62.7 \\
    Diffusion raw          & 67.8 & 50.2 & 54.2 & 49.1 \\
    All three                         & 64.8 & 52.9 & 55.7 & 51.6 \\
    \quad + FF++ replay      & 73.4 & 64.0 & 79.8 & 72.7 \\
    \midrule
    Full \noseam and FF++        & \textbf{80.4} & \textbf{67.0} & \textbf{83.7} & \textbf{78.8} \\
    \bottomrule
  \end{tabular}}
\end{table}

\begin{figure*}[t]
  \centering
  \includegraphics[width=\linewidth]{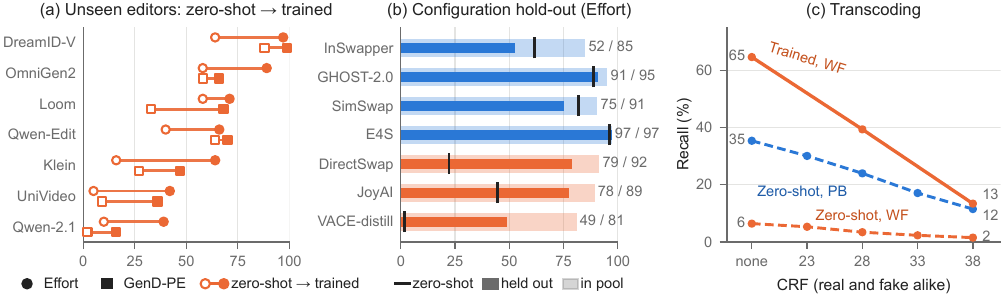}
  \caption{Generalization of \noseam training.
        \textbf{(a)} Recall at 1\% FPR on the seven unseen whole-frame methods, zero-shot as hollow and fine-tuned as filled markers.
    \textbf{(b)} Effort's recall on the seven training configurations with a main-set cell. Ticks are zero-shot, dark bars hold that configuration out, and light bars train on all nine.
    \textbf{(c)} Real and fake videos transcoded alike with libx264, where none is one further CRF-17 pass. Zero-shot averages ten detectors on InSwapper and GHOST-2.0 for PB and on VACE-distill, UniVideo and DirectSwap for WF. Trained averages fine-tuned Effort and GenD-PE on the same WF cells.}
  \label{fig:generalization}
\end{figure*}

This section tests whether training on \noseam generalizes to unseen whole-frame editors, what in the data carries the transfer, and whether the gain survives transcoding. Sec.~F of \supp{} gives the training details and further results.

\subsection{Setup}
\label{sec:training-setup}
Six detectors (Effort~\cite{yan2024orthogonal}, GenD-PE~\cite{yermakov2026deepfake}, Forensics Adapter~\cite{cui2025forensics}, SBI~\cite{shiohara2022detecting}, NPR~\cite{tan2024rethinking}, DFD-FCG~\cite{han2025towards}) are fine-tuned on 1,195 identities from the DirectSwap~\cite{wang2025directswap} training split, with 150 validation identities, all disjoint from both test sets. 
The training pool has nine configurations, 7,400 frames per configuration: InSwapper~\cite{haofanwang}, GHOST-2.0~\cite{groshev2022ghost}, SimSwap~\cite{chen2020simswap}, E4S~\cite{liu2023fine}, hard-composited DirectSwap, raw DirectSwap, raw full-step VACE-14B~\cite{jiang2025vace}, VACE-distill and JoyAI~\cite{xiao2026joyai}. 
Main-set methods whose generator is in the pool are \emph{seen}, including DirectSwap with background preservation. The other eleven are \emph{unseen}: the four paste-back methods of \cref{tab:ablation} and the seven whole-frame methods of \cref{tab:training} (listed in Sec.~F of \supp).
Each detector keeps its official recipe at half the official learning rate, and \emph{zero-shot} denotes its official weights in the same wrapper. Thresholds are re-estimated per trained detector, and results use seed 0; a second seed of the full recipe changes the whole-frame and unseen means of Effort and GenD-PE by at most 0.7 points. 
The recipe adds FF++~\cite{rossler2019faceforensics++} \emph{replay} to limit forgetting and VAE round-tripped real videos, labelled real, so that decoder traces alone do not mark a video as fake.

\subsection{Training on \noseam transfers to unseen editors}
\label{sec:training-fix}
As shown in \cref{fig:generalization}a, training on \noseam transfers to whole-frame editors it never saw: on the seven unseen methods, Effort's mean recall rises from 35.8\% to 67.0\% and GenD-PE's from 40.3\% to 57.3\%, with every method improving for both detectors.
UniVideo and Qwen-Image-2.1 remain the hardest.
\Cref{tab:training} shows that the other four detectors also gain, from 0.3--20.0\% to 14.9--32.5\%.
The transfer does not follow the decoders seen in training: editors whose decoder never appears in training gain up to 48 points, against 33 for DreamID-V, which shares its VAE with the pool, and the trained Effort flags at most 4.4\% of real videos round-tripped through five VAEs.

\subsection{Whole-frame data, not more paste-back data}
\label{sec:training-data}
\Cref{tab:ablation} shows that training on GAN paste-back forgeries does not help on whole-frame edits, whereas training on whole-frame outputs does, even when they are pasted back with a hard edge. On the same training identities and recipe, GAN-based paste-back training alone lowers Effort's recall on the seven unseen whole-frame methods from 35.8\% to 27.7\%, and six paste-back methods, two of them diffusion-based, at the same frame budget leave it at 30.7\%. Adding hard-composited diffusion outputs raises it to 50.5\%, and the raw outputs of the same two generators alone reach 50.2\%; the same diffusion content transfers equally with and without the composite, so the gain comes from the content, not from teaching the detector that a missing seam means fake.

As an out-of-domain reference, fine-tuning with the identical recipe on the 30 training-split methods of DF40 brings Effort to 8.4\% whole-frame recall, but it also loses the unseen paste-back methods (73.8\% to 13.7\%): the run reflects a domain shift as much as a missing pipeline (Sec.~F of \supp), so the same-data rows above are the controlled evidence.

\Cref{fig:generalization}b shows that transfer also holds inside the pool. When a whole-frame configuration is held out, Effort trained on the rest still detects it far above zero-shot, from 22\% to 79\% for DirectSwap, 44\% to 78\% for JoyAI and 2\% to 49\% for VACE-distill, helped in part by the related full-step VACE-14B and the other DirectSwap form, whereas held-out paste-back configurations stay within ten points of zero-shot.

Coverage must also be balanced against forgetting. Without replay, training Effort on all three data types lowers its recall on DF40 face swaps from 67.9\% to 51.6\% and on unseen paste-back methods from 73.8\% to 55.7\%, and FF++ replay restores them to 72.7\% and 79.8\%.

\paragraph{Robustness to transcoding.}
\label{sec:training-transcode}
As shown in \cref{fig:generalization}c, transcoding real and fake videos alike lowers every detector: at CRF 38, zero-shot recall on paste-back forgeries falls from 35.4\% to 11.5\%, and fine-tuned Effort and GenD-PE fall from 64.7\% to 13.4\% on whole-frame edits. Compression is thus a separate axis of robustness, which training on \noseam does not address but its transcoding protocol makes measurable, as detailed in Sec.~E of \supp{}.

\section{Conclusion}
\label{sec:discussion}
\noseam shows that the editing pipeline is an axis along which detectors fail: on common sources and references, strong paste-back detection does not transfer to whole-frame edits, and the edits detectors miss most are those viewers most often judge real.
Restoring boundary and blur raises detection on fixed outputs, yet some whole-frame edits are detected without either, so the gap is not only the missing seam. Training on whole-frame content from \noseam, not on more paste-back data, transfers to unseen editors, though not to transcoded videos.
Benchmarks should therefore vary the pipeline, not only the method, and \noseam makes this measurable.
Sec.~G of \supp{} discusses limitations.

\section*{LLM Usage Statement}
We used Claude in preparing this paper. In the text, it polished the wording and drafted some sentences in the discussion of results from the authors' findings, all of which the authors then reviewed and edited. In the code, it helped write and edit the plotting and analysis scripts. In the analysis, it cross-checked the numbers in the text, tables, and captions against each other and against our result files. We also asked it for feedback on drafts. It was not used to design or run experiments, and the research ideas, claims, and conclusions are the authors' own. The edited videos in the dataset were generated with the editing models that the paper evaluates. The authors reviewed all LLM-written code, verified every plotted value, suggested edit, and flagged number against the source records, and take full responsibility for the content.

{
    \small
    \bibliographystyle{ieeenat_fullname}
    \bibliography{main}
}

\clearpage
\maketitlesupplementary
\appendix

\renewcommand{\thetable}{S\arabic{table}}
\renewcommand{\thefigure}{S\arabic{figure}}
\setcounter{table}{0}\setcounter{figure}{0}

\noindent\emph{Plain numbers (Tab.~2, Fig.~5, Sec.~3.4) refer to the main paper. Tables of this supplement carry an S (Tab.~S1), and its sections carry a letter (Sec.~A).}

This supplement contains eight sections. Sec.~A details the benchmark: inventory, generation settings, encoding and identity controls, identity transfer and RefGAP. Sec.~B reports every detector on every cell, with the evaluation protocol, headline intervals, regression checks, the aligned set, per-detector intervention results and the clothing and background tracks. Sec.~C describes the human study and its per-method results. Sec.~D gives the mechanism diagnostics: output properties, the frequency analysis of the blur cue and region attribution. Sec.~E covers robustness to resizing and transcoding and the identity-based detectors. Sec.~F gives the training details and results, including the data ablations, DF40 training, configuration hold-out, never-seen methods and the VAE analyses. Sec.~G discusses limitations, and Sec.~H data and ethics.

\section{Benchmark details}
\label{sec:supp-data}

\Cref{tab:supp-inventory,tab:supp-inventory-tb} list every generation configuration in \noseam with its valid clips and source identities after all exclusions. The main test set uses the cross-ID protocol P2 on new identities. The aligned set uses the same-ID protocol P1 on the HeadSwapBench test split. Whole-frame and image cells keep every output: 1,963 per cell on the main set and 1,027 on the aligned set. Paste-back cells are smaller for three reasons. Clips in which the tool left a frame unchanged were dropped. Of the 21,426 paste-back clips scanned, a further 93 (0.43\%) edited nobody or the wrong person and were removed after manual review. Finally, 327 clips whose identities overlap public datasets were removed, which leaves 21,006. The counts do not certify that the reference identity was transferred. In particular, the face-swap modes of JoyAI and Loom sometimes alter hair or leave the identity unchanged. 

\paragraph{Identity transfer.}
If many whole-frame outputs kept the source identity, failed edits could explain the gap instead of the pipeline. We therefore score the main set again without such outputs and measure the change. We call a clip an identity failure when its output is at least as close, by ArcFace~\cite{deng2019arcface} similarity, to the source as to the reference identity. Six whole-frame cells have many such clips: UniVideo and DirectSwap 43\%, Qwen-Image-Edit 41\%, Loom 29\%, and 47\% and 34\% for Loom and JoyAI in face-swap mode. In contrast, the outputs of the hardest editor, VACE-distill, barely resemble the source person (median similarity 0.02). Dropping the identity failures raises the Top-4 AUC of five of these cells by 0.02--0.04 (\cref{tab:supp-idfilter}). DirectSwap and the other cells change by at most 0.01. Clips that keep the source identity are thus harder to detect, but only slightly. Over the six whole-frame head-swap cells, recall rises by 2.7 points on average, against a gap of 45.3 points. Failed identity transfer therefore does not explain the gap. Identity transfer does not predict detectability across methods either (\cref{tab:supp-idsim}). Qwen-Image-2.1 transfers identity best and is among the least detected. DreamID-V transfers well and is the most detected whole-frame editor. DirectSwap transfers weakly and is hard to detect.

\paragraph{Additional configurations.}
Three aligned-set configurations are released as additional intervention data: full-step VACE-14B, its hard composite, and the hard composite of DirectSwap. They are not counted in the paste-back or whole-frame group scores. They appear only in the configuration hold-out check of \cref{sec:supp-train}. Tab.~1 counts 21 generators. They are the generators of the 19 main-set methods, with DirectSwap with and without background preservation counted once, plus three used only outside the main set. These three are full-step VACE-14B for the aligned-set interventions, and VACE-1.3B and classic compositing for clothing and background swap.
\begin{table*}[t]
  \centering
  \caption{\noseam inventory for head and face editing, after all exclusions. Main set: protocol P2 (cross-ID, new identities); aligned set: protocol P1 (same-ID, HeadSwapBench test split). Clips: valid clips (images for image editors); IDs: source identities. Frames: frames per main-set clip (1 = image); aligned-set clips keep their source length (53--121 frames; UniVideo 61). (F): face-swap mode. $^\ast$Identity clusters. $^\dagger$Intervention arms of Sec.~5, not part of any group average. Head-swap paste-back: GHOST-2.0~\cite{groshev2022ghost}, HeadSwap~\cite{lesliezhoa}, REFace~\cite{baliah2025realistic}; face-swap paste-back: InSwapper~\cite{haofanwang}, SimSwap~\cite{chen2020simswap}, E4S~\cite{liu2023fine}, IP-Adapter~\cite{ye2023ip}, DiffSwap~\cite{zhao2023diffswap}.}
  \label{tab:supp-inventory}
  \small\setlength{\tabcolsep}{4pt}
  \begin{tabular}{@{}lllrrrrr@{}}
    \toprule
    & & & & \multicolumn{2}{c}{Main (P2)} & \multicolumn{2}{c}{Aligned (P1)} \\
    \cmidrule(lr){5-6}\cmidrule(l){7-8}
    Method & Pipeline & Task & Frames & Clips & IDs & Clips & IDs \\
    \midrule
    GHOST-2.0        & Paste-back  & Head & 121 & 1,808 & 391 & 1,004 & 100 \\
    HeadSwap     & Paste-back  & Head & 121 & 1,710 & 393 & 1,018 & 102 \\
    REFace       & Paste-back  & Head & 121 & 1,571 & 389 & 1,012 & 101 \\
    InSwapper    & Paste-back  & Face & 121 & 1,925 & 396 & 1,027 & 102 \\
    SimSwap      & Paste-back  & Face & 121 & 1,630 & 381 &   997 &  99 \\
    E4S          & Paste-back  & Face & 121 & 1,164 & 343 &   958 & 100 \\
    IP-Adapter   & Paste-back  & Face & 121 & 1,962 & 396 & 1,027 & 102 \\
    DiffSwap     & Paste-back  & Face & 121 & 1,227 & 347 &   966 & 100 \\
    \midrule
    VACE-distill       & Whole-frame & Head & 121     & 1,963 & 396 & 1,027 & 102 \\
    UniVideo           & Whole-frame & Head & 61      & 1,963 & 396 & 1,027 & 102 \\
    DirectSwap         & Whole-frame & Head & 121     & 1,963 & 396 & 1,027 & 102 \\
    DirectSwap bg-keep & Whole-frame & Head & 121     & 1,963 & 396 & 1,027 & 102 \\
    JoyAI          & Whole-frame & Head & 121     & 1,963 & 396 & 1,027 & 102 \\
    Loom           & Whole-frame & Head & 49--121 & 1,963 & 396 & 1,027 & 102 \\
    DreamID-V          & Whole-frame & Face & 121     & 1,963 & 396 & 1,027 & 102 \\
    VACE-distill (F)   & Whole-frame & Face & 121     & 1,963 & 396 & -- & -- \\
    JoyAI (F)      & Whole-frame & Face & 121     & 1,963 & 396 & -- & -- \\
    Loom (F)       & Whole-frame & Face & 49--121 & 1,963 & 396 & -- & -- \\
    \midrule
    Klein     & Image & Head & 1 & 1,963 & 396 & 1,027 & 102 \\
    OmniGen2  & Image & Head & 1 & 1,963 & 396 & 1,027 & 102 \\
    Qwen-Image-Edit & Image & Head & 1 & 1,963 & 396 & 1,027 & 102 \\
    Qwen-Image-2.1   & Image & Head & 1 & 1,963 & 396 & 1,027 & 102 \\
    \midrule
    VACE-14B$^\dagger$               & Whole-frame & Head & -- & -- & -- & 1,027 & 102 \\
    DirectSwap, hard composite$^\dagger$ & Whole-frame & Head & -- & -- & -- & 1,027 & 102 \\
    VACE-14B, hard composite$^\dagger$   & Whole-frame & Head & -- & -- & -- & 1,027 & 102 \\
    \midrule
    Real videos (core)       & -- & -- & 121 & 2,470 & 494          & 689 & 102 \\
    Real videos (additional) & -- & -- & 121 & 7,581 & 6,331$^\ast$ & --  & -- \\
    Real frames              & -- & -- & 1   & 2,470 & 494          & 689 & 102 \\
    \bottomrule
  \end{tabular}
\end{table*}

\begin{table}[t]
  \centering
  \caption{Clothing and background swap inventory. Each backbone's edit is kept whole-frame (WF) and hard-composited onto its source (HC). Sources: distinct source clips.}
  \label{tab:supp-inventory-tb}
  \resizebox{\linewidth}{!}{%
  \begin{tabular}{@{}llcc@{}}
    \toprule
    Backbone & Type & Clothing HC\,/\,WF & Background HC\,/\,WF \\
    \midrule
    VACE-1.3B & Video & 300\,/\,300 & 298\,/\,298 \\
    Loom      & Video & 300\,/\,300 & 298\,/\,298 \\
    JoyAI     & Video & 300\,/\,300 & 298\,/\,298 \\
    Klein     & Image & 300\,/\,300 & 298\,/\,298 \\
    OmniGen2  & Image & 300\,/\,300 & 298\,/\,298 \\
    Qwen-Image-Edit & Image & 300\,/\,300 & 298\,/\,298 \\
    Classic composite & Video & -- & 298\,/\,-- \\
    \midrule
    Sources               & & 300 & 298 \\
    Frames per clip       & & 61  & 65 \\
    Real videos\,/\,frames & & 1,000\,/\,1,000 & 931\,/\,931 \\
    \bottomrule
  \end{tabular}
  }
\end{table}

\begin{table}[t]
  \centering
  \caption{Effect of dropping identity failures, clips whose output is at least as close to the source as to the reference identity (main set, Top-4). Dropped: share of the cell's clips left out of this check only. $\Delta$: change in AUC and in recall at 1\% FPR (points) after removal. Negatives are the 2,470 core real videos, so absolute values differ slightly from Tab.~2; only differences are compared. (F): face-swap mode.}
  \label{tab:supp-idfilter}
  \small\setlength{\tabcolsep}{4pt}
  \begin{tabular}{@{}lccc@{}}
    \toprule
    Cell & Dropped & $\Delta$AUC & $\Delta$Recall \\
    \midrule
    UniVideo        & 43\% & +.043 & +2.5 \\
    Loom (F)        & 47\% & +.025 & +13.8 \\
    JoyAI (F)       & 34\% & +.023 & +7.6 \\
    Qwen-Image-Edit & 41\% & +.019 & +7.3 \\
    Loom            & 29\% & +.016 & +7.5 \\
    \midrule
    Other whole-frame cells & 2--43\% & $-$.006 to +.010 & $\leq$2.7 \\
    Paste-back cells        & 0--15\% & $\leq$+.003 & $\leq$1.4 \\
    \bottomrule
  \end{tabular}
\end{table}

\begin{table}[t]
  \centering
  \caption{Identity transfer on the main set (ArcFace, median over 8 frames per clip). Ref.\ and Src.: similarity of the output to the reference and to the source person. Closer: share of clips at least as close to the source as to the reference. $\geq$0.6: share of clips with source similarity of 0.6 or more. (F): face-swap mode.}
  \label{tab:supp-idsim}
  \small\setlength{\tabcolsep}{3pt}
  \resizebox{\linewidth}{!}{%
  \begin{tabular}{@{}llrcccc@{}}
    \toprule
    & Method & Clips & Ref. & Src. & Closer (\%) & $\geq$0.6 (\%) \\
    \midrule
    PB & InSwapper  & 1,925 & .87 & .07 & 0 & 0 \\
    PB & GHOST-2.0  & 1,808 & .48 & .08 & 6 & 3 \\
    PB & SimSwap    & 1,630 & .43 & .17 & 8 & 1 \\
    PB & REFace     & 1,571 & .40 & .03 & 2 & 1 \\
    PB & DiffSwap   & 1,227 & .36 & .24 & 15 & 0 \\
    PB & E4S        & 1,164 & .28 & .11 & 13 & 1 \\
    PB & HeadSwap   & 1,710 & .27 & .03 & 5 & 1 \\
    PB & IP-Adapter & 1,962 & .17 & .01 & 4 & 0 \\
    \midrule
    WF & Qwen-Image-2.1  & 1,963 & .93 & .01 & 3 & 3 \\
    WF & Klein           & 1,963 & .75 & .03 & 10 & 6 \\
    WF & DreamID-V       & 1,963 & .73 & .06 & 2 & 1 \\
    WF & OmniGen2        & 1,963 & .69 & .02 & 4 & 1 \\
    WF & UniVideo        & 1,963 & .50 & .14 & 43 & 36 \\
    WF & VACE-distill    & 1,963 & .45 & .02 & 4 & 0 \\
    WF & VACE-distill (F) & 1,963 & .29 & .08 & 16 & 2 \\
    WF & JoyAI           & 1,963 & .42 & .05 & 12 & 4 \\
    WF & JoyAI (F)       & 1,963 & .24 & .10 & 34 & 11 \\
    WF & Qwen-Image-Edit & 1,963 & .40 & .10 & 41 & 30 \\
    WF & Loom            & 1,963 & .33 & .09 & 29 & 13 \\
    WF & Loom (F)        & 1,963 & .24 & .21 & 47 & 21 \\
    WF & DirectSwap      & 1,963 & .23 & .18 & 43 & 1 \\
    WF & DirectSwap bg-keep & 1,963 & .23 & .17 & 43 & 1 \\
    \bottomrule
  \end{tabular}}
\end{table}

\begin{table*}[t]
  \centering
  \caption{Generation settings on the main set. Video outputs are resized to $512^2$, retimed to 24\,fps with frames kept, capped at 121 frames and encoded once with libx264 at CRF 17 (yuv420p). Two exceptions: Loom resamples to 24\,fps at generation, and JoyAI outputs carry one additional CRF-16 encode before the common pass. Image editors edit the middle frame and output PNG. RefGAP uses its default settings. ``--'': not applicable or not set.}
  \label{tab:supp-gen}
  \small\setlength{\tabcolsep}{3pt}
  \resizebox{\linewidth}{!}{%
  \begin{tabular}{@{}llllll@{}}
    \toprule
    Method & Task & Backbone / weights & Steps & Guidance & Edit region and post-processing \\
    \midrule
    GHOST-2.0 & Head & Aligner + Blender + LaMa & -- & -- & soft head mask, blended back \\
    HeadSwap & Head & HeadSwap & -- & -- & eroded parsing mask, composited \\
    REFace & Head & REFace (FFHQ head swap) & 30 (DDIM) & 3.5 & 1024 aligned crop, alpha-composited \\
    InSwapper & Face & inswapper\_128 (insightface) & -- & -- & 128 aligned crop, pasted back \\
    SimSwap & Face & SimSwap-512 & -- & -- & 512 face crop, parsing-mask paste-back \\
    E4S & Face & E4S2024 + face-vid2vid + GPEN & -- & -- & aligned crop, pasted back \\
    IP-Adapter & Face & SD1.5 inpainting + IP-Adapter & 30 (DDIM) & 7.5 & head mask, latent blending, strength 0.7 \\
    DiffSwap & Face & DiffSwap & 50 (DDIM) & -- & FFHQ-aligned 256, mask repair, pasted back \\
    \midrule
    VACE-distill & Head / face & Wan2.1-VACE-14B + lightx2v CFG/step-distillation LoRA & 6 & 1.0 & head box or face ellipse masked; none \\
    UniVideo & Head & UniVideo (HunyuanVideo + Qwen2.5-VL-7B) & 30 & 7.0 / image 2.0 & instruction only, 61 frames; none \\
    DirectSwap & Head & Wan2.1-VACE-1.3B, fine-tuned & 30 (UniPC) & 5.0 & full frame; none \\
    DirectSwap bg-keep & Head & same generation & 30 & 5.0 & attention-mask soft composite ($\sigma{=}8$) \\
    JoyAI & Head / face & JoyAI-Video-Edit + MiMo-VL-7B & 2 & -- & head mask or face ellipse; RefGAP, all layers \\
    Loom & Head / face & LoomVideo & 50 & edit 2.5 / visual 1.5 & head mask or face ellipse; RefGAP, layers 15--29 \\
    DreamID-V & Face & Wan2.1-T2V-1.3B + DreamID-V & 20 (UniPC) & image 4.0 & DWPose mask; none \\
    \midrule
    Klein & Head (image) & FLUX.2-klein-4B & 4 & 1.0 & head mask; RefGAP, second half of layers \\
    OmniGen2 & Head (image) & OmniGen2 & 50 & 5.0 / image 2.0 & head mask; RefGAP, all layers \\
    Qwen-Image-Edit & Head (image) & Qwen-Image-Edit-2509, at $512^2$ & 20 (main) / 40 (aligned) & true-CFG 4.0 & head mask; RefGAP, all layers \\
    Qwen-Image-2.1 & Head (image) & Qwen-Image-2.1, $1024^2 \to 512^2$ & 40 & none & head mask; RefGAP, layers 16--31 \\
    \bottomrule
  \end{tabular}}
\end{table*}

\paragraph{Encoding and identity controls.}
Main-set clips are re-cut from 3,038 VFHQ~\cite{xie2022vfhq} source videos that HeadSwapBench does not use, with a head box of scale 1.4, at $512{\times}512$ and 121 frames. Their source frame rates are 24, 25, 30 and 60\,fps (about 17\%, 55\%, 24\% and 3\% of clips). The aligned set is the HeadSwapBench test split. Before the exclusions below, it holds 434 HDTF~\cite{zhang2021flow}, 353 VFHQ and 253 FEED~\cite{drobyshev2024emoportraits} clips of 104 identities, at $512{\times}512$, mostly 16\,fps and 121 frames. Every real and fake video is retimed to 24\,fps with its frames kept, capped at 121 frames and encoded once with libx264 at CRF 17 (yuv420p). Loom is the exception to the retiming: it resamples its input to 24\,fps at generation and outputs 49--121 frames, depending on the source frame rate. \Cref{tab:supp-gen} lists the generation settings. The LoRA of VACE-distill distills both guidance and sampling steps; it was trained on Wan2.1-T2V-14B and is applied to VACE-14B. IP-Adapter generates only the masked region and blends it with the source in latent space. Its frames are therefore decoded as a whole and carry no pixel-level seam. We still count it as a paste-back method, because it generates only a local region. It is the least detected paste-back method (Top-4 recall 40\%), so counting it as paste-back lowers the paste-back average. JoyAI outputs carry one additional encode before the common pass, at their native $504^2$ and CRF 16. JoyAI is detected more often than the whole-frame head-swap average (36\% against 21.9\%), so the gap does not rest on it. The main set has 10,051 real-video negatives. Of these, 2,470 come from the 494 core identities. The other 7,581 are additional videos from about 6,331 identity clusters, with at most five clips per original source video. The core identities therefore do not describe the whole negative pool. In total, ten identities that overlap Celeb-DF, FF++ or DF26 were removed with all their clips: seven confirmed by manual review and three probable matches. Both identities removed from the aligned set are confirmed.

\paragraph{RefGAP editors.}
Without guidance, Loom, JoyAI and the image editors often leave the source identity in place. We therefore run them with RefGAP~\cite{wang2026mind}, a training-free attention guidance. It raises the attention of the edited region to the reference image, which strengthens consistency with the reference identity. All of them output 512-resolution results. Qwen-Image-2.1 generates natively at $1024^2$ and is then resized to 512. For comparison, we also generated each of these editors without RefGAP on the aligned set. The values below are detector means of AUC / recall, over 29 detectors for video cells and 21 for image cells. RefGAP raises the detector mean for Loom (0.621 / 7.6\% $\to$ 0.696 / 16.2\%), JoyAI (0.669 / 7.8\% $\to$ 0.731 / 10.7\%) and Klein (0.634 / 8.3\% $\to$ 0.686 / 11.0\%). It lowers OmniGen2's AUC (0.834 $\to$ 0.783) at similar recall (28.5\% $\to$ 28.7\%). Using RefGAP therefore makes three of the four editors easier to detect, so it does not inflate the whole-frame difficulty in the main tables. A separate Qwen comparison uses RefGAP in both arms. Native $1024^2$ generation followed by resizing is harder to detect than 512 generation (0.878 / 37.1\% $\to$ 0.756 / 22.7\%). The tables use $512^2$ generation for Qwen-Image-Edit, which is the more detectable of the two settings. For Qwen-Image-2.1 they use native $1024^2$ generation downsampled to $512^2$.

\section{Detection results}
\label{sec:supp-panel}
This section reports every detector on every cell, using the protocol of Sec.~3.4 with the details below.

\paragraph{Evaluation protocol.}
Four details add to Sec.~3.4. First, a video's score is the mean of its frame scores, except for video-level detectors, which score the clip as a whole. Second, recall at 1\% FPR is read from the ROC curve by linear interpolation at FPR $=0.01$. Third, bootstrap intervals resample identities with replacement, fakes and real videos together (6,825 identities on the main set, 1,000 draws), and re-estimate the threshold in each draw. Fourth, AEROBLADE scores a frame by the negative of its smaller LPIPS~\cite{zhang2018unreasonable} reconstruction error under the Wan and OmniGen2 autoencoders.

\paragraph{Detector panel.}
\label{sec:supp-detectors}
\Cref{tab:supp-detectors} lists the 29 detectors with their input and family. DeepfakeBench refers to the benchmark of~\cite{yan2023deepfakebench}. The eight video detectors are not applied to single images, which leaves the 21 frame-level detectors for image cells. Face-forgery detectors share one crop per clip. A box covering the whole head is detected once on the real video and reused for every forgery of that clip, and 8 frames are sampled. This choice serves the comparison. Real and fake are cropped identically, so any score difference comes from the content, not from the crop. If faces were re-detected on each forgery, the box could move, for example when a head swap changes the head size or a whole-frame edit drifts slightly. The crop itself would then become a cue. The box also keeps the hair and head outline in view. Head swaps edit these regions, and tight face alignment would cut them off. In addition, every detector scores the same clips with the same input. The cost is small. Compared with each detector's official alignment with 32 frames, four face-forgery detectors lose at most 1.1 AUC points on Celeb-DF v2 and 2.5 on DF26. If anything, our crops therefore make \noseam look slightly harder. DFD-FCG~\cite{han2025towards} is scored on the clips it processes successfully, at least 95\% of every cell.

\begin{table*}[t]
  \centering
  \caption{Detector panel. Input: face crop or full frame; video: scores the clip as a whole (no image cells). Family: detectors that share a backbone and training recipe, used for the clustered bootstrap of \cref{tab:slope}.}
  \label{tab:supp-detectors}
  \small\setlength{\tabcolsep}{3pt}
  \begin{tabular}{@{}lll@{}}
    \toprule
    Detector & Input & Family \\
    \midrule
    Xception, EffNet-B4, SPSL, SRM, F3Net, RECCE, CORE & Face crop & DeepfakeBench CNN \\
    SBI, LAA-Net, FakeFormer, Forensics Adapter, Effort, VLAForge & Face crop & each its own \\
    GenD, GenD-PE & Face crop & GenD \\
    AltFreezing, DFD-FCG & Face crop, video & each its own \\
    \midrule
    UnivFD, FatFormer, NPR, AEROBLADE & Full frame & each its own \\
    DRCT-ConvB, DRCT-CLIP & Full frame & DRCT \\
    AIGVDet, AIGVDet-flow, AIGVDet-rgb & Full frame, video & AIGVDet \\
    D3, D3-CLIP16 & Full frame, video & D3 \\
    MM-Det & Full frame, video & its own \\
    \bottomrule
  \end{tabular}
\end{table*}

\paragraph{Main test set.}
\Cref{tab:supp-main-pb,tab:supp-main-wf,tab:supp-main-img} give AUC and recall for all 29 detectors on every cell of the main set. The group results of Sec.~4 average these cells. Individually, the Top-4 detectors reach 56.6--77.9\% recall on paste-back and 27.0--31.3\% on whole-frame video methods. Most detectors outside the Top-4 stay below 10\% recall on every whole-frame cell. The few that score higher on whole-frame than on paste-back cells are weak on both (Sec.~4.1). DirectSwap with background preservation scores like DirectSwap (Top-4 .831 / 19 against .824 / 19). The reason is that its composite is not one of those in Tab.~4. It restores only the background pixels that the model judged unedited, through a wide attention-derived mask. On 200 main-set clips it changes 13\% of frame pixels on average, typically far from the head. The median changed pixel lies 123\,px from the head mask. Within 9\,px of the head, only 0.7\% of the region changes (median 0.08\%). The soft composite of Tab.~4, in contrast, replaces every pixel outside that region. It therefore leaves the head and its surroundings generated and adds neither cue.

\begin{table*}[t]
  \centering
  \caption{Main test set (P2), paste-back cells, all 29 detectors. Negatives: 10,051 real videos. AUC / recall (\%) at 1\% FPR. Face-forgery detectors score face crops, generated-content detectors full frames. Mean: over all 29 detectors.}
  \label{tab:supp-main-pb}
  \scriptsize\setlength{\tabcolsep}{4pt}\renewcommand{\arraystretch}{0.95}
  \begin{tabular}{@{}lcccccccc@{}}
    \toprule
    Detector & GHOST-2.0 & HeadSwap & REFace & InSwapper & SimSwap & E4S & IP-Ad. & DiffSwap \\
    \midrule
    \multicolumn{9}{@{}l}{\textit{Face-forgery (face crops)}} \\
    Xception & .569\,/\,4 & .559\,/\,2 & .486\,/\,1 & .691\,/\,6 & .691\,/\,8 & .457\,/\,1 & .582\,/\,2 & .631\,/\,2 \\
    EffNet-B4 & .550\,/\,2 & .624\,/\,3 & .502\,/\,1 & .662\,/\,5 & .625\,/\,4 & .549\,/\,2 & .526\,/\,1 & .622\,/\,1 \\
    SPSL & .563\,/\,2 & .486\,/\,0 & .631\,/\,4 & .660\,/\,3 & .744\,/\,7 & .493\,/\,3 & .555\,/\,1 & .684\,/\,3 \\
    SRM & .512\,/\,1 & .497\,/\,0 & .494\,/\,1 & .647\,/\,6 & .646\,/\,3 & .494\,/\,0 & .585\,/\,2 & .518\,/\,0 \\
    F3Net & .482\,/\,1 & .476\,/\,1 & .527\,/\,1 & .636\,/\,3 & .633\,/\,4 & .404\,/\,0 & .618\,/\,1 & .602\,/\,0 \\
    RECCE & .491\,/\,1 & .441\,/\,1 & .518\,/\,1 & .660\,/\,3 & .666\,/\,4 & .453\,/\,1 & .597\,/\,1 & .519\,/\,0 \\
    CORE & .537\,/\,2 & .425\,/\,0 & .520\,/\,1 & .692\,/\,3 & .649\,/\,3 & .462\,/\,1 & .606\,/\,1 & .531\,/\,0 \\
    SBI & .643\,/\,5 & .571\,/\,2 & .542\,/\,1 & .846\,/\,18 & .678\,/\,7 & .798\,/\,24 & .771\,/\,7 & .884\,/\,14 \\
    LAA-Net & .462\,/\,1 & .429\,/\,0 & .403\,/\,0 & .542\,/\,1 & .556\,/\,1 & .589\,/\,1 & .543\,/\,1 & .640\,/\,1 \\
    AltFreezing & .620\,/\,2 & .628\,/\,3 & .535\,/\,1 & .568\,/\,1 & .567\,/\,1 & .637\,/\,4 & .312\,/\,0 & .751\,/\,11 \\
    DFD-FCG & .911\,/\,38 & .791\,/\,8 & .875\,/\,33 & .844\,/\,23 & .853\,/\,26 & .862\,/\,29 & .676\,/\,4 & .545\,/\,1 \\
    FA & .926\,/\,45 & .886\,/\,28 & .801\,/\,16 & .883\,/\,30 & .956\,/\,60 & .977\,/\,78 & .854\,/\,16 & .973\,/\,60 \\
    FakeFormer & .567\,/\,2 & .406\,/\,0 & .586\,/\,3 & .698\,/\,5 & .705\,/\,9 & .718\,/\,15 & .726\,/\,3 & .890\,/\,18 \\
    Effort & .992\,/\,89 & .977\,/\,79 & .984\,/\,82 & .946\,/\,61 & .976\,/\,82 & .995\,/\,96 & .942\,/\,53 & .985\,/\,82 \\
    GenD & .975\,/\,57 & .960\,/\,46 & .961\,/\,45 & .956\,/\,53 & .974\,/\,72 & .991\,/\,88 & .931\,/\,28 & .982\,/\,65 \\
    VLAForge & .988\,/\,80 & .980\,/\,74 & .974\,/\,63 & .961\,/\,58 & .986\,/\,81 & .995\,/\,92 & .946\,/\,35 & .992\,/\,82 \\
    GenD-PE & .988\,/\,82 & .973\,/\,61 & .955\,/\,49 & .982\,/\,66 & .966\,/\,61 & .995\,/\,92 & .954\,/\,43 & .983\,/\,63 \\
    \midrule
    \multicolumn{9}{@{}l}{\textit{Generated-content (full frames)}} \\
    UnivFD & .944\,/\,52 & .954\,/\,63 & .939\,/\,56 & .711\,/\,16 & .789\,/\,23 & .926\,/\,41 & .913\,/\,42 & .817\,/\,25 \\
    FatFormer & .983\,/\,91 & .968\,/\,85 & .946\,/\,79 & .737\,/\,30 & .796\,/\,35 & .976\,/\,88 & .921\,/\,62 & .876\,/\,56 \\
    NPR & .397\,/\,0 & .465\,/\,0 & .428\,/\,0 & .440\,/\,0 & .429\,/\,0 & .490\,/\,0 & .404\,/\,0 & .402\,/\,0 \\
    DRCT-ConvB & .500\,/\,0 & .851\,/\,21 & .765\,/\,10 & .547\,/\,1 & .531\,/\,0 & .676\,/\,3 & .966\,/\,54 & .622\,/\,1 \\
    DRCT-CLIP & .797\,/\,8 & .796\,/\,9 & .772\,/\,8 & .671\,/\,3 & .720\,/\,7 & .771\,/\,4 & .773\,/\,5 & .657\,/\,2 \\
    AEROBLADE & .538\,/\,0 & .305\,/\,0 & .465\,/\,0 & .525\,/\,1 & .533\,/\,1 & .390\,/\,1 & .570\,/\,1 & .501\,/\,1 \\
    D3 & .448\,/\,0 & .533\,/\,1 & .460\,/\,1 & .549\,/\,1 & .553\,/\,1 & .583\,/\,2 & .354\,/\,0 & .391\,/\,0 \\
    D3-CLIP16 & .460\,/\,0 & .467\,/\,0 & .437\,/\,1 & .501\,/\,1 & .501\,/\,1 & .502\,/\,1 & .292\,/\,0 & .447\,/\,0 \\
    AIGVDet & .553\,/\,3 & .890\,/\,45 & .423\,/\,1 & .498\,/\,1 & .365\,/\,1 & .735\,/\,8 & .570\,/\,2 & .579\,/\,3 \\
    AIGVDet-flow & .685\,/\,3 & .856\,/\,38 & .510\,/\,1 & .536\,/\,1 & .498\,/\,1 & .693\,/\,5 & .668\,/\,2 & .634\,/\,2 \\
    AIGVDet-rgb & .481\,/\,1 & .830\,/\,9 & .410\,/\,0 & .482\,/\,0 & .355\,/\,0 & .690\,/\,2 & .507\,/\,1 & .532\,/\,1 \\
    MM-Det & .480\,/\,0 & .492\,/\,1 & .425\,/\,0 & .532\,/\,1 & .470\,/\,0 & .422\,/\,0 & .473\,/\,1 & .536\,/\,1 \\
    \midrule
    Mean (all scored) & .657\,/\,20 & .673\,/\,20 & .630\,/\,16 & .676\,/\,14 & .669\,/\,17 & .680\,/\,23 & .660\,/\,13 & .680\,/\,17 \\
    Top-4 & .986\,/\,77 & .972\,/\,65 & .968\,/\,60 & .961\,/\,60 & .975\,/\,74 & .994\,/\,92 & .943\,/\,40 & .986\,/\,73 \\
    \bottomrule
  \end{tabular}
\end{table*}

\begin{table*}[t]
  \centering
  \caption{Main test set (P2), whole-frame video cells (F: face-swap mode). Negatives: 10,051 real videos (UniVideo: first 61 frames). AUC / recall (\%) at 1\% FPR. Face-forgery detectors score face crops, generated-content detectors full frames. Mean: over all 29 detectors.}
  \label{tab:supp-main-wf}
  \resizebox{\linewidth}{!}{%
  \begin{tabular}{@{}lcccccccccc@{}}
    \toprule
    Detector & VACE-d. & UniVideo & DS & DS-bg & JoyAI & Loom & DreamID-V & VACE-d.\,(F) & JoyAI\,(F) & Loom\,(F) \\
    \midrule
    \multicolumn{11}{@{}l}{\textit{Face-forgery (face crops)}} \\
    Xception & .565\,/\,2 & .625\,/\,5 & .609\,/\,4 & .611\,/\,5 & .818\,/\,15 & .770\,/\,8 & .875\,/\,36 & .656\,/\,4 & .834\,/\,19 & .774\,/\,7 \\
    EffNet-B4 & .496\,/\,2 & .601\,/\,4 & .573\,/\,3 & .574\,/\,3 & .740\,/\,5 & .718\,/\,5 & .825\,/\,23 & .567\,/\,2 & .753\,/\,7 & .727\,/\,4 \\
    SPSL & .491\,/\,1 & .628\,/\,4 & .597\,/\,2 & .598\,/\,2 & .750\,/\,5 & .798\,/\,7 & .846\,/\,18 & .557\,/\,1 & .749\,/\,7 & .774\,/\,6 \\
    SRM & .541\,/\,2 & .621\,/\,3 & .600\,/\,3 & .602\,/\,3 & .749\,/\,4 & .712\,/\,2 & .888\,/\,45 & .605\,/\,3 & .774\,/\,6 & .717\,/\,2 \\
    F3Net & .590\,/\,3 & .664\,/\,6 & .581\,/\,2 & .582\,/\,3 & .762\,/\,7 & .734\,/\,5 & .861\,/\,32 & .633\,/\,3 & .795\,/\,9 & .741\,/\,4 \\
    RECCE & .567\,/\,2 & .646\,/\,3 & .563\,/\,2 & .565\,/\,2 & .756\,/\,5 & .736\,/\,4 & .860\,/\,25 & .646\,/\,2 & .778\,/\,6 & .734\,/\,3 \\
    CORE & .502\,/\,2 & .636\,/\,4 & .555\,/\,2 & .556\,/\,2 & .807\,/\,7 & .752\,/\,4 & .846\,/\,29 & .566\,/\,2 & .836\,/\,12 & .750\,/\,4 \\
    SBI & .413\,/\,0 & .474\,/\,1 & .706\,/\,4 & .705\,/\,4 & .830\,/\,7 & .744\,/\,7 & .865\,/\,20 & .402\,/\,1 & .858\,/\,14 & .702\,/\,4 \\
    LAA-Net & .510\,/\,1 & .584\,/\,1 & .435\,/\,1 & .437\,/\,1 & .599\,/\,1 & .514\,/\,0 & .537\,/\,1 & .498\,/\,1 & .621\,/\,0 & .524\,/\,0 \\
    AltFreezing & .327\,/\,0 & .281\,/\,1 & .575\,/\,2 & .577\,/\,2 & .607\,/\,2 & .461\,/\,0 & .480\,/\,1 & .466\,/\,1 & .634\,/\,3 & .479\,/\,1 \\
    DFD-FCG & .559\,/\,1 & .668\,/\,3 & .747\,/\,8 & .748\,/\,9 & .769\,/\,8 & .795\,/\,11 & .870\,/\,31 & .571\,/\,1 & .763\,/\,11 & .775\,/\,10 \\
    FA & .564\,/\,1 & .635\,/\,5 & .750\,/\,10 & .755\,/\,10 & .877\,/\,19 & .883\,/\,27 & .930\,/\,46 & .592\,/\,2 & .898\,/\,25 & .891\,/\,26 \\
    FakeFormer & .431\,/\,0 & .531\,/\,2 & .528\,/\,1 & .530\,/\,1 & .782\,/\,4 & .784\,/\,12 & .591\,/\,2 & .472\,/\,0 & .816\,/\,9 & .770\,/\,9 \\
    Effort & .505\,/\,2 & .593\,/\,6 & .789\,/\,22 & .799\,/\,23 & .931\,/\,44 & .938\,/\,58 & .959\,/\,64 & .546\,/\,2 & .939\,/\,52 & .932\,/\,55 \\
    GenD & .612\,/\,2 & .645\,/\,7 & .809\,/\,15 & .815\,/\,16 & .941\,/\,32 & .945\,/\,49 & .977\,/\,68 & .671\,/\,4 & .943\,/\,44 & .944\,/\,50 \\
    VLAForge & .601\,/\,2 & .640\,/\,7 & .827\,/\,19 & .833\,/\,19 & .949\,/\,41 & .952\,/\,54 & .963\,/\,56 & .584\,/\,2 & .953\,/\,52 & .949\,/\,52 \\
    GenD-PE & .644\,/\,2 & .688\,/\,7 & .870\,/\,19 & .876\,/\,20 & .948\,/\,28 & .918\,/\,33 & .994\,/\,88 & .731\,/\,4 & .950\,/\,36 & .922\,/\,33 \\
    \midrule
    \multicolumn{11}{@{}l}{\textit{Generated-content (full frames)}} \\
    UnivFD & .656\,/\,3 & .643\,/\,4 & .747\,/\,14 & .775\,/\,16 & .904\,/\,44 & .882\,/\,29 & .726\,/\,14 & .611\,/\,2 & .903\,/\,40 & .882\,/\,29 \\
    FatFormer & .545\,/\,1 & .589\,/\,5 & .797\,/\,31 & .820\,/\,38 & .884\,/\,50 & .816\,/\,35 & .812\,/\,37 & .529\,/\,1 & .866\,/\,47 & .801\,/\,29 \\
    NPR & .499\,/\,0 & .685\,/\,0 & .568\,/\,0 & .519\,/\,0 & .349\,/\,0 & .456\,/\,0 & .577\,/\,0 & .457\,/\,0 & .362\,/\,0 & .504\,/\,0 \\
    DRCT-ConvB & .700\,/\,8 & .655\,/\,11 & .676\,/\,8 & .690\,/\,9 & .780\,/\,9 & .753\,/\,5 & .880\,/\,34 & .676\,/\,5 & .772\,/\,10 & .742\,/\,3 \\
    DRCT-CLIP & .430\,/\,0 & .564\,/\,1 & .519\,/\,0 & .526\,/\,1 & .763\,/\,4 & .701\,/\,3 & .727\,/\,5 & .453\,/\,0 & .773\,/\,5 & .701\,/\,3 \\
    AEROBLADE & .653\,/\,2 & .670\,/\,1 & .296\,/\,0 & .308\,/\,0 & .686\,/\,0 & .515\,/\,0 & .666\,/\,3 & .617\,/\,1 & .680\,/\,0 & .551\,/\,0 \\
    D3 & .492\,/\,1 & .632\,/\,3 & .485\,/\,1 & .477\,/\,1 & .504\,/\,0 & .452\,/\,1 & .510\,/\,1 & .495\,/\,1 & .491\,/\,0 & .418\,/\,0 \\
    D3-CLIP16 & .469\,/\,1 & .661\,/\,3 & .500\,/\,1 & .507\,/\,1 & .446\,/\,0 & .475\,/\,0 & .515\,/\,1 & .475\,/\,1 & .436\,/\,0 & .470\,/\,1 \\
    AIGVDet & .512\,/\,2 & .339\,/\,0 & .744\,/\,4 & .735\,/\,4 & .361\,/\,1 & .312\,/\,0 & .691\,/\,3 & .414\,/\,1 & .325\,/\,0 & .287\,/\,0 \\
    AIGVDet-flow & .599\,/\,2 & .449\,/\,1 & .618\,/\,3 & .628\,/\,2 & .702\,/\,4 & .487\,/\,0 & .581\,/\,2 & .545\,/\,1 & .674\,/\,3 & .461\,/\,0 \\
    AIGVDet-rgb & .467\,/\,0 & .334\,/\,0 & .760\,/\,5 & .739\,/\,4 & .248\,/\,0 & .300\,/\,0 & .701\,/\,2 & .383\,/\,0 & .213\,/\,0 & .278\,/\,0 \\
    MM-Det & .246\,/\,0 & .403\,/\,0 & .550\,/\,1 & .538\,/\,1 & .634\,/\,2 & .350\,/\,0 & .471\,/\,0 & .306\,/\,0 & .616\,/\,2 & .375\,/\,0 \\
    \midrule
    Mean (all scored) & .524\,/\,2 & .579\,/\,3 & .634\,/\,6 & .635\,/\,7 & .720\,/\,12 & .678\,/\,12 & .759\,/\,24 & .542\,/\,2 & .724\,/\,14 & .675\,/\,12 \\
    Top-4 & .591\,/\,2 & .642\,/\,7 & .824\,/\,19 & .831\,/\,19 & .942\,/\,36 & .938\,/\,48 & .973\,/\,69 & .633\,/\,3 & .946\,/\,46 & .937\,/\,47 \\
    \bottomrule
  \end{tabular}}
\end{table*}

\begin{table*}[t]
  \centering
  \small
  \caption{Main test set (P2), image-editor cells (middle frame). Negatives: 2,470 real frames. AUC / recall (\%) at 1\% FPR. Face-forgery detectors score face crops, generated-content detectors full frames; ``--'': the eight video detectors are not applied to single images. Mean: over the 21 detectors that score the cell.}
  \label{tab:supp-main-img}
  \begin{tabular}{@{}lcccc@{}}
    \toprule
    Detector & Klein & OmniGen2 & Qwen-Image-Edit & Qwen-Image-2.1  \\
    \midrule
    \multicolumn{5}{@{}l}{\textit{Face-forgery (face crops)}} \\
    Xception & .611\,/\,11 & .734\,/\,24 & .844\,/\,15 & .419\,/\,1 \\
    EffNet-B4 & .557\,/\,7 & .692\,/\,20 & .832\,/\,23 & .452\,/\,2 \\
    SPSL & .588\,/\,3 & .734\,/\,9 & .769\,/\,7 & .514\,/\,1 \\
    SRM & .658\,/\,12 & .758\,/\,18 & .818\,/\,12 & .460\,/\,1 \\
    F3Net & .651\,/\,10 & .783\,/\,24 & .879\,/\,34 & .404\,/\,1 \\
    RECCE & .624\,/\,7 & .717\,/\,11 & .853\,/\,18 & .429\,/\,1 \\
    CORE & .624\,/\,10 & .786\,/\,29 & .911\,/\,49 & .400\,/\,1 \\
    SBI & .659\,/\,2 & .845\,/\,15 & .909\,/\,23 & .487\,/\,1 \\
    LAA-Net & .578\,/\,1 & .672\,/\,1 & .658\,/\,1 & .525\,/\,1 \\
    AltFreezing & -- & -- & -- & -- \\
    DFD-FCG & -- & -- & -- & -- \\
    FA & .706\,/\,10 & .840\,/\,28 & .845\,/\,24 & .488\,/\,1 \\
    FakeFormer & .526\,/\,1 & .679\,/\,4 & .797\,/\,16 & .466\,/\,1 \\
    Effort & .704\,/\,16 & .909\,/\,58 & .847\,/\,40 & .612\,/\,10 \\
    GenD & .760\,/\,13 & .924\,/\,44 & .943\,/\,48 & .664\,/\,2 \\
    VLAForge & .772\,/\,13 & .923\,/\,44 & .875\,/\,33 & .716\,/\,7 \\
    GenD-PE & .849\,/\,27 & .948\,/\,58 & .970\,/\,64 & .658\,/\,2 \\
    \midrule
    \multicolumn{5}{@{}l}{\textit{Generated-content (full frames)}} \\
    UnivFD & .564\,/\,4 & .870\,/\,33 & .742\,/\,19 & .728\,/\,14 \\
    FatFormer & .684\,/\,19 & .941\,/\,72 & .923\,/\,67 & .853\,/\,47 \\
    NPR & .722\,/\,0 & .754\,/\,0 & .907\,/\,1 & .571\,/\,0 \\
    DRCT-ConvB & .795\,/\,16 & .910\,/\,38 & .939\,/\,45 & .121\,/\,0 \\
    DRCT-CLIP & .733\,/\,6 & .792\,/\,14 & .743\,/\,7 & .311\,/\,0 \\
    AEROBLADE & .711\,/\,4 & .917\,/\,38 & .833\,/\,14 & .325\,/\,0 \\
    D3 & -- & -- & -- & -- \\
    D3-CLIP16 & -- & -- & -- & -- \\
    AIGVDet & -- & -- & -- & -- \\
    AIGVDet-flow & -- & -- & -- & -- \\
    AIGVDet-rgb & -- & -- & -- & -- \\
    MM-Det & -- & -- & -- & -- \\
    \midrule
    Mean (all scored) & .670\,/\,9 & .816\,/\,28 & .849\,/\,27 & .505\,/\,4 \\
    Top-4 & .771\,/\,17 & .926\,/\,51 & .909\,/\,46 & .662\,/\,5 \\
    \bottomrule
  \end{tabular}
\end{table*}

\paragraph{Headline intervals and common clips.}
Paste-back cells keep only the clips their tool edited successfully, so cells of different methods do not hold exactly the same clips. \Cref{tab:supp-headline-ci} repeats the headline comparison on the clips that every method in the comparison produced. On the 1,368 clips common to the nine head-swap cells, the head-swap gap moves from 45.3 to 43.6 points. On the 965 clips common to the eight paste-back and seven whole-frame video methods, their gap moves from 38.8 to 37.1 points. Both gaps narrow by 1.7 points and remain large, so the differing clip sets do not explain them.

\begin{table*}[t]
  \centering
  \caption{Top-4 recall (\%) at 1\% FPR with 95\% identity-bootstrap intervals (1,000 draws). Common clips: every cell restricted to the clips present in all cells of the comparison.}
  \label{tab:supp-headline-ci}
  \small\setlength{\tabcolsep}{3pt}
  \begin{tabular}{@{}lccc@{}}
    \toprule
    Comparison & Paste-back & Whole-frame & Difference \\
    \midrule
    Head swap, all clips (Tab.~2) & 67.2 [64.6, 69.7] & 21.9 [20.4, 23.9] & 45.3 [43.5, 46.8] \\
    Head swap, common clips (9 cells, 1,368 each) & 65.7 [63.1, 68.5] & 22.1 [20.5, 24.0] & 43.6 [41.8, 45.3] \\
    All video methods, all clips & 67.5 [65.3, 69.9] & 28.7 [27.1, 30.7] & 38.8 [37.5, 40.1] \\
    All video methods, common clips (15 cells, 965 each) & 66.3 [63.9, 68.9] & 29.2 [27.5, 31.3] & 37.1 [35.6, 38.5] \\
    Face swap, all clips (Tab.~2) & 67.7 [65.6, 70.1] & 41.4 [39.3, 43.8] & 26.3 [25.0, 27.7] \\
    \bottomrule
  \end{tabular}
\end{table*}

\paragraph{Regression robustness.}
Each detector is one point: its mean AUC on the whole-frame methods against its mean AUC on the paste-back methods. We fit an ordinary-least-squares (OLS) line through these points. A slope below one means that a gain on paste-back carries over only in part. The slope stays below one with the core real-video pool alone and on the aligned set (\cref{tab:slope}). Its interval is bootstrapped over 18 detector families, so that detectors sharing a backbone and training recipe are not counted as independent. The seven DeepfakeBench CNN baselines (Xception, EffNet-B4, SPSL, SRM, F3Net, RECCE, CORE) form one family. The variants of GenD, DRCT, AIGVDet and D3 form one family each. Every other detector is its own family. The range covers five slope estimators: OLS, attenuation-corrected OLS, Deming regression, a fit to family means, and the median over draws that keep one detector per family. On the main set, twelve detectors have higher mean AUC on whole-frame than on paste-back methods. All twelve have paste-back AUC below 0.70, the threshold for a strong detector in Sec.~4.1. Seven of them are the DeepfakeBench CNN baselines.

\begin{table*}[t]
  \centering
  \caption{Whole-frame vs.\ paste-back AUC regression across the 29 detectors (8 paste-back vs.\ 7 whole-frame video methods), one point per detector. OLS slope and $r$: least-squares slope and Pearson correlation. Range: across slope estimators. CI: 18-family bootstrap (\cref{tab:supp-detectors}). WF$>$PB: detectors above the diagonal of Fig.~3.}
  \label{tab:slope}
  \small
  \begin{tabular}{@{}lccccc@{}}
    \toprule
    Test set (real videos) & OLS slope & $r$ & Range & 95\% CI & WF$>$PB \\
    \midrule
    Main set (10,051)            & \textbf{0.548} & 0.846 & 0.548--0.615 & [0.413, 0.701] & 12 \\
    Main set, core pool (2,470)  & 0.575 & 0.845 & 0.575--0.629 & [0.426, 0.726] & 11 \\
    Aligned set (689)            & 0.696 & 0.839 & 0.696--0.760 & [0.538, 0.821] & \phantom{0}9 \\
    \bottomrule
  \end{tabular}
\end{table*}

\paragraph{Aligned set.}
On the aligned set, paste-back cells are again easier than whole-frame cells, for the mean of all 29 detectors and for the Top-4 (\cref{tab:aligned}). Per-cell results are in \cref{tab:supp-al-pb,tab:supp-al-wf}. The aligned set has 689 real videos from 102 identities. The identity-bootstrap 95\% interval of the realized FPR at the 1\% threshold is therefore 8.7 points wide, against 0.43 on the main set. Aligned-set recall thus indicates direction only. The interventions of Sec.~5 edit decoded frames and re-encode them at CRF 17, so the unmodified outputs and the real videos are given the same extra decode and re-encode. The unmodified row of Tab.~4 therefore has Top-4 AUC .708 / .827 / .620 for VACE-distill, UniVideo and DirectSwap. The same cells in \cref{tab:supp-al-wf} are encoded once and score higher (.760 / .853 / .640). Only differences within Tab.~4 are compared. The aligned set also ranks these three editors differently from the main set (.591 / .642 / .824 in Tab.~2). There are two reasons. Its inputs already carry a VACE-inpainted head. Its protocol is also the one DirectSwap is trained on, so DirectSwap's outputs lie closest to the real video. The interventions are paired differences on the same outputs and do not depend on this ranking.

\begin{table}[t]
  \centering
  \caption{Aligned set against the main set (AUC / recall at 1\% FPR, \%). Values are group averages of the per-cell rows in \cref{tab:supp-al-pb,tab:supp-al-wf} and \cref{tab:supp-main-pb,tab:supp-main-wf}. Both sets use the same 8 paste-back and 7 whole-frame video methods; face-swap-mode and image cells are excluded.}
  \label{tab:aligned}
  \small\setlength{\tabcolsep}{3pt}
  \begin{tabular}{@{}lcccc@{}}
    \toprule
    & \multicolumn{2}{c}{Aligned set (P1)} & \multicolumn{2}{c}{Main set (P2)} \\
    \cmidrule(lr){2-3}\cmidrule(l){4-5}
    Group & All 29 & Top-4 & All 29 & Top-4 \\
    \midrule
    Paste-back  & .726 / 21.3 & .976 / 56.8 & .666 / 17.5 & .973 / 67.5 \\
    Whole-frame & .660 / 12.7 & .821 / 19.4 & .647 / \phantom{0}9.5 & .820 / 28.7 \\
    \bottomrule
  \end{tabular}
\end{table}
\begin{table*}[t]
  \centering
  \caption{Aligned set (P1), paste-back cells. Negatives: 689 real videos, so recall is directional. AUC / recall (\%) at 1\% FPR. Face-forgery detectors score face crops, generated-content detectors full frames. Mean: over all 29 detectors.}
  \label{tab:supp-al-pb}
  \begin{tabular}{@{}lcccccccc@{}}
    \toprule
    Detector & GHOST-2.0 & HeadSwap & REFace & InSwapper & SimSwap & E4S & IP-Ad. & DiffSwap \\
    \midrule
    \multicolumn{9}{@{}l}{\textit{Face-forgery (face crops)}} \\
    Xception & .548\,/\,2 & .780\,/\,11 & .785\,/\,14 & .845\,/\,22 & .804\,/\,16 & .584\,/\,2 & .844\,/\,21 & .682\,/\,1 \\
    EffNet-B4 & .570\,/\,4 & .748\,/\,15 & .722\,/\,12 & .789\,/\,14 & .712\,/\,9 & .571\,/\,5 & .746\,/\,15 & .640\,/\,1 \\
    SPSL & .506\,/\,1 & .630\,/\,6 & .758\,/\,12 & .789\,/\,11 & .762\,/\,12 & .480\,/\,2 & .787\,/\,9 & .612\,/\,1 \\
    SRM & .498\,/\,2 & .736\,/\,10 & .807\,/\,27 & .843\,/\,42 & .822\,/\,32 & .594\,/\,1 & .869\,/\,45 & .624\,/\,0 \\
    F3Net & .522\,/\,0 & .722\,/\,7 & .764\,/\,12 & .813\,/\,19 & .753\,/\,10 & .525\,/\,2 & .793\,/\,14 & .677\,/\,1 \\
    RECCE & .503\,/\,1 & .688\,/\,7 & .768\,/\,16 & .816\,/\,18 & .792\,/\,12 & .574\,/\,1 & .834\,/\,22 & .577\,/\,1 \\
    CORE & .531\,/\,5 & .642\,/\,6 & .796\,/\,18 & .870\,/\,35 & .751\,/\,19 & .579\,/\,2 & .841\,/\,28 & .640\,/\,3 \\
    SBI & .513\,/\,2 & .561\,/\,1 & .621\,/\,3 & .829\,/\,27 & .569\,/\,7 & .571\,/\,3 & .823\,/\,19 & .748\,/\,5 \\
    LAA-Net & .564\,/\,1 & .605\,/\,1 & .527\,/\,1 & .666\,/\,2 & .643\,/\,2 & .680\,/\,2 & .681\,/\,1 & .717\,/\,2 \\
    AltFreezing & .643\,/\,2 & .720\,/\,5 & .585\,/\,3 & .575\,/\,2 & .534\,/\,1 & .594\,/\,4 & .456\,/\,3 & .777\,/\,11 \\
    DFD-FCG & .919\,/\,49 & .828\,/\,23 & .962\,/\,72 & .949\,/\,61 & .905\,/\,46 & .820\,/\,25 & .870\,/\,37 & .626\,/\,3 \\
    FA & .865\,/\,38 & .915\,/\,41 & .944\,/\,62 & .975\,/\,74 & .981\,/\,81 & .922\,/\,56 & .935\,/\,53 & .985\,/\,76 \\
    FakeFormer & .488\,/\,2 & .388\,/\,1 & .495\,/\,2 & .749\,/\,22 & .541\,/\,10 & .466\,/\,2 & .644\,/\,4 & .901\,/\,20 \\
    Effort & .971\,/\,73 & .950\,/\,61 & .995\,/\,95 & .983\,/\,85 & .984\,/\,83 & .974\,/\,77 & .960\,/\,70 & .987\,/\,84 \\
    GenD & .937\,/\,18 & .953\,/\,8 & .988\,/\,38 & .984\,/\,55 & .977\,/\,42 & .945\,/\,19 & .978\,/\,37 & .974\,/\,20 \\
    VLAForge & .959\,/\,36 & .961\,/\,22 & .990\,/\,60 & .988\,/\,61 & .991\,/\,61 & .977\,/\,42 & .962\,/\,26 & .990\,/\,50 \\
    GenD-PE & .981\,/\,70 & .971\,/\,57 & .996\,/\,90 & .994\,/\,90 & .970\,/\,69 & .989\,/\,78 & .991\,/\,83 & .983\,/\,60 \\
    \midrule
    \multicolumn{9}{@{}l}{\textit{Generated-content (full frames)}} \\
    UnivFD & .923\,/\,66 & .922\,/\,68 & .951\,/\,74 & .826\,/\,42 & .800\,/\,35 & .868\,/\,48 & .881\,/\,50 & .836\,/\,41 \\
    FatFormer & .862\,/\,63 & .690\,/\,27 & .954\,/\,80 & .759\,/\,39 & .800\,/\,41 & .819\,/\,51 & .809\,/\,45 & .811\,/\,49 \\
    NPR & .294\,/\,0 & .414\,/\,0 & .327\,/\,0 & .383\,/\,0 & .357\,/\,0 & .423\,/\,1 & .387\,/\,0 & .332\,/\,0 \\
    DRCT-ConvB & .633\,/\,0 & .885\,/\,21 & .982\,/\,73 & .837\,/\,9 & .888\,/\,29 & .923\,/\,40 & .997\,/\,91 & .930\,/\,35 \\
    DRCT-CLIP & .722\,/\,7 & .739\,/\,7 & .890\,/\,31 & .738\,/\,8 & .802\,/\,14 & .731\,/\,6 & .821\,/\,13 & .606\,/\,1 \\
    AEROBLADE & .647\,/\,5 & .477\,/\,1 & .632\,/\,1 & .738\,/\,8 & .757\,/\,11 & .636\,/\,1 & .735\,/\,6 & .764\,/\,11 \\
    D3 & .597\,/\,0 & .767\,/\,0 & .605\,/\,0 & .675\,/\,1 & .703\,/\,1 & .688\,/\,0 & .696\,/\,1 & .585\,/\,0 \\
    D3-CLIP16 & .501\,/\,1 & .543\,/\,1 & .502\,/\,1 & .582\,/\,1 & .599\,/\,1 & .534\,/\,1 & .541\,/\,1 & .583\,/\,1 \\
    AIGVDet & .473\,/\,0 & .986\,/\,85 & .485\,/\,0 & .415\,/\,0 & .395\,/\,0 & .754\,/\,7 & .563\,/\,1 & .483\,/\,1 \\
    AIGVDet-flow & .786\,/\,11 & .988\,/\,82 & .735\,/\,9 & .642\,/\,2 & .626\,/\,4 & .803\,/\,13 & .772\,/\,9 & .693\,/\,4 \\
    AIGVDet-rgb & .254\,/\,0 & .894\,/\,9 & .338\,/\,0 & .294\,/\,0 & .267\,/\,0 & .671\,/\,3 & .422\,/\,1 & .374\,/\,0 \\
    MM-Det & .661\,/\,4 & .673\,/\,4 & .568\,/\,2 & .606\,/\,1 & .571\,/\,1 & .556\,/\,1 & .605\,/\,1 & .594\,/\,1 \\
    \midrule
    Mean (all scored) & .651\,/\,16 & .751\,/\,20 & .740\,/\,28 & .757\,/\,26 & .726\,/\,22 & .698\,/\,17 & .767\,/\,24 & .715\,/\,17 \\
    Top-4 & .962\,/\,49 & .959\,/\,37 & .992\,/\,71 & .987\,/\,73 & .980\,/\,64 & .971\,/\,54 & .973\,/\,54 & .984\,/\,54 \\
    \bottomrule
  \end{tabular}
\end{table*}

\begin{table*}[t]
  \centering
  \caption{Aligned set (P1), whole-frame video and image cells. Negatives: 689 real videos (images: 689 real frames), so recall is directional. AUC / recall (\%) at 1\% FPR. Face-forgery detectors score face crops, generated-content detectors full frames; ``--'': the eight video detectors are not applied to single images. Mean: over the detectors that score the cell.}
  \label{tab:supp-al-wf}
  \resizebox{\linewidth}{!}{%
  \begin{tabular}{@{}lccccccccccc@{}}
    \toprule
    Detector & VACE-d. & UniVideo & DS & DS-bg & JoyAI & Loom & DreamID-V & Klein & OmniGen2 & Qwen-Image-Edit & Qwen-Image-2.1  \\
    \midrule
    \multicolumn{12}{@{}l}{\textit{Face-forgery (face crops)}} \\
    Xception & .772\,/\,16 & .812\,/\,20 & .589\,/\,4 & .552\,/\,3 & .877\,/\,17 & .810\,/\,13 & .935\,/\,63 & .654\,/\,5 & .691\,/\,13 & .900\,/\,26 & .582\,/\,2 \\
    EffNet-B4 & .673\,/\,16 & .719\,/\,18 & .545\,/\,3 & .535\,/\,3 & .798\,/\,11 & .740\,/\,14 & .837\,/\,42 & .614\,/\,13 & .657\,/\,23 & .838\,/\,39 & .547\,/\,6 \\
    SPSL & .715\,/\,8 & .738\,/\,15 & .553\,/\,4 & .543\,/\,3 & .821\,/\,11 & .800\,/\,15 & .868\,/\,36 & .649\,/\,3 & .711\,/\,10 & .848\,/\,12 & .617\,/\,4 \\
    SRM & .815\,/\,32 & .820\,/\,34 & .606\,/\,7 & .578\,/\,6 & .884\,/\,19 & .839\,/\,26 & .949\,/\,78 & .703\,/\,16 & .738\,/\,23 & .918\,/\,47 & .663\,/\,8 \\
    F3Net & .771\,/\,21 & .802\,/\,21 & .564\,/\,5 & .544\,/\,3 & .823\,/\,10 & .782\,/\,15 & .906\,/\,54 & .640\,/\,7 & .707\,/\,12 & .891\,/\,31 & .562\,/\,7 \\
    RECCE & .780\,/\,20 & .802\,/\,17 & .574\,/\,4 & .538\,/\,2 & .805\,/\,6 & .797\,/\,15 & .913\,/\,53 & .685\,/\,4 & .681\,/\,9 & .892\,/\,20 & .627\,/\,3 \\
    CORE & .694\,/\,13 & .764\,/\,18 & .545\,/\,3 & .527\,/\,3 & .858\,/\,19 & .803\,/\,23 & .904\,/\,58 & .613\,/\,5 & .706\,/\,17 & .929\,/\,48 & .558\,/\,2 \\
    SBI & .447\,/\,0 & .566\,/\,3 & .545\,/\,3 & .527\,/\,2 & .789\,/\,8 & .663\,/\,6 & .914\,/\,41 & .602\,/\,4 & .762\,/\,10 & .910\,/\,26 & .466\,/\,1 \\
    LAA-Net & .574\,/\,1 & .631\,/\,1 & .503\,/\,1 & .511\,/\,1 & .611\,/\,1 & .569\,/\,1 & .667\,/\,1 & .593\,/\,1 & .662\,/\,0 & .751\,/\,1 & .611\,/\,1 \\
    AltFreezing & .407\,/\,1 & .381\,/\,1 & .511\,/\,1 & .516\,/\,1 & .685\,/\,5 & .351\,/\,0 & .390\,/\,1 & -- & -- & -- & -- \\
    DFD-FCG & .724\,/\,7 & .802\,/\,19 & .665\,/\,5 & .638\,/\,4 & .784\,/\,15 & .876\,/\,32 & .957\,/\,70 & -- & -- & -- & -- \\
    FA & .823\,/\,19 & .844\,/\,27 & .689\,/\,6 & .676\,/\,5 & .908\,/\,35 & .948\,/\,51 & .966\,/\,73 & .774\,/\,8 & .822\,/\,30 & .947\,/\,48 & .584\,/\,1 \\
    FakeFormer & .386\,/\,1 & .626\,/\,3 & .450\,/\,1 & .452\,/\,1 & .818\,/\,11 & .679\,/\,7 & .579\,/\,7 & .482\,/\,0 & .643\,/\,3 & .790\,/\,18 & .470\,/\,1 \\
    Effort & .665\,/\,5 & .789\,/\,16 & .588\,/\,3 & .601\,/\,3 & .873\,/\,22 & .934\,/\,56 & .951\,/\,64 & .717\,/\,10 & .906\,/\,50 & .902\,/\,41 & .601\,/\,7 \\
    GenD & .762\,/\,2 & .871\,/\,5 & .598\,/\,0 & .606\,/\,0 & .946\,/\,6 & .959\,/\,20 & .987\,/\,44 & .760\,/\,4 & .890\,/\,29 & .967\,/\,43 & .702\,/\,0 \\
    VLAForge & .754\,/\,1 & .826\,/\,3 & .658\,/\,0 & .676\,/\,0 & .936\,/\,4 & .963\,/\,25 & .967\,/\,30 & .796\,/\,5 & .914\,/\,37 & .947\,/\,40 & .724\,/\,1 \\
    GenD-PE & .860\,/\,19 & .928\,/\,31 & .718\,/\,6 & .707\,/\,5 & .938\,/\,32 & .932\,/\,44 & 1.000\,/\,99 & .901\,/\,30 & .935\,/\,53 & .990\,/\,78 & .699\,/\,4 \\
    \midrule
    \multicolumn{12}{@{}l}{\textit{Generated-content (full frames)}} \\
    UnivFD & .575\,/\,9 & .590\,/\,9 & .539\,/\,3 & .567\,/\,4 & .668\,/\,19 & .786\,/\,37 & .709\,/\,27 & .450\,/\,2 & .826\,/\,46 & .536\,/\,9 & .542\,/\,4 \\
    FatFormer & .581\,/\,11 & .633\,/\,17 & .459\,/\,2 & .518\,/\,3 & .580\,/\,11 & .696\,/\,26 & .910\,/\,65 & .587\,/\,13 & .914\,/\,70 & .925\,/\,72 & .813\,/\,43 \\
    NPR & .381\,/\,0 & .405\,/\,2 & .487\,/\,0 & .365\,/\,0 & .314\,/\,0 & .252\,/\,0 & .476\,/\,0 & .585\,/\,4 & .581\,/\,8 & .819\,/\,22 & .524\,/\,4 \\
    DRCT-ConvB & .690\,/\,18 & .695\,/\,10 & .691\,/\,11 & .666\,/\,9 & .899\,/\,27 & .921\,/\,32 & .989\,/\,89 & .926\,/\,48 & .947\,/\,62 & .991\,/\,86 & .201\,/\,0 \\
    DRCT-CLIP & .596\,/\,2 & .769\,/\,13 & .483\,/\,2 & .487\,/\,1 & .706\,/\,4 & .701\,/\,5 & .887\,/\,27 & .871\,/\,20 & .816\,/\,34 & .851\,/\,22 & .336\,/\,0 \\
    AEROBLADE & .739\,/\,9 & .762\,/\,13 & .411\,/\,0 & .417\,/\,1 & .702\,/\,2 & .560\,/\,2 & .852\,/\,29 & .813\,/\,30 & .940\,/\,62 & .882\,/\,51 & .319\,/\,2 \\
    D3 & .554\,/\,0 & .677\,/\,2 & .503\,/\,0 & .506\,/\,0 & .606\,/\,0 & .648\,/\,1 & .574\,/\,1 & -- & -- & -- & -- \\
    D3-CLIP16 & .433\,/\,0 & .550\,/\,1 & .451\,/\,0 & .449\,/\,1 & .475\,/\,0 & .535\,/\,1 & .480\,/\,1 & -- & -- & -- & -- \\
    AIGVDet & .570\,/\,2 & .385\,/\,0 & .562\,/\,2 & .508\,/\,1 & .427\,/\,0 & .310\,/\,0 & .824\,/\,4 & -- & -- & -- & -- \\
    AIGVDet-flow & .582\,/\,2 & .391\,/\,1 & .600\,/\,2 & .593\,/\,1 & .759\,/\,8 & .416\,/\,0 & .583\,/\,2 & -- & -- & -- & -- \\
    AIGVDet-rgb & .547\,/\,2 & .372\,/\,3 & .544\,/\,3 & .479\,/\,1 & .183\,/\,0 & .282\,/\,0 & .873\,/\,24 & -- & -- & -- & -- \\
    MM-Det & .170\,/\,0 & .288\,/\,0 & .572\,/\,1 & .501\,/\,1 & .740\,/\,8 & .623\,/\,3 & .452\,/\,1 & -- & -- & -- & -- \\
    \midrule
    Mean (all scored) & .622\,/\,8 & .663\,/\,11 & .559\,/\,3 & .544\,/\,2 & .731\,/\,11 & .696\,/\,16 & .803\,/\,37 & .686\,/\,11 & .783\,/\,29 & .878\,/\,37 & .559\,/\,5 \\
    Top-4 & .760\,/\,7 & .853\,/\,14 & .640\,/\,2 & .647\,/\,2 & .923\,/\,16 & .947\,/\,36 & .976\,/\,59 & .793\,/\,12 & .911\,/\,42 & .952\,/\,50 & .681\,/\,3 \\
    \bottomrule
  \end{tabular}}
\end{table*}

\paragraph{Hard composite per detector.}
\Cref{tab:supp-seam-det} gives, for every detector, the change in AUC when the whole-frame outputs of Tab.~4 are hard-composited onto the real video. It uses the same clips, negatives and bootstrap draws as Tab.~4, so its Top-4 row equals Tab.~4.

\begin{table}[t]
  \centering
  \caption{Change in AUC from a hard composite of the same whole-frame output, per detector (aligned set, 1,027 clips per editor; 95\% identity-bootstrap intervals). Detectors are ordered by main-set paste-back AUC (PB AUC). The line separates those at or above 0.70.}
  \label{tab:supp-seam-det}
  \scriptsize\setlength{\tabcolsep}{2.5pt}
  \resizebox{\linewidth}{!}{%
  \begin{tabular}{@{}lcccc@{}}
    \toprule
    Detector & PB AUC & VACE-distill & UniVideo & DirectSwap \\
    \midrule
    VLAForge         & .978 & +.129 [+.094, +.167] & +.149 [+.112, +.203] & +.178 [+.136, +.229] \\
    Effort           & .974 & +.166 [+.129, +.207] & +.197 [+.136, +.251] & +.187 [+.129, +.235] \\
    GenD-PE          & .974 & +.133 [+.077, +.197] & +.088 [+.062, +.116] & +.184 [+.147, +.218] \\
    GenD             & .966 & +.142 [+.092, +.199] & +.138 [+.097, +.186] & +.175 [+.143, +.208] \\
    FA               & .907 & +.071 [+.040, +.101] & +.119 [+.082, +.163] & +.102 [+.063, +.145] \\
    FatFormer        & .900 & +.344 [+.284, +.430] & +.355 [+.283, +.422] & +.289 [+.214, +.387] \\
    UnivFD           & .874 & +.189 [+.148, +.244] & +.385 [+.332, +.442] & +.189 [+.117, +.264] \\
    DFD-FCG          & .795 & +.115 [+.084, +.148] & +.130 [+.097, +.167] & +.106 [+.064, +.149] \\
    DRCT-CLIP        & .745 & +.021 [+.013, +.033] & +.053 [+.037, +.080] & +.030 [+.019, +.046] \\
    SBI              & .717 & +.106 [+.076, +.135] & +.144 [+.099, +.192] & +.053 [+.038, +.074] \\
    \midrule
    DRCT-ConvB       & .682 & +.014 [+.004, +.022] & +.035 [+.020, +.050] & +.018 [$-$.001, +.040] \\
    FakeFormer       & .662 & +.050 [+.031, +.065] & +.027 [+.007, +.046] & +.019 [+.003, +.034] \\
    AIGVDet-flow     & .635 & $-$.011 [$-$.027, +.007] & +.145 [+.081, +.216] & $-$.042 [$-$.072, $-$.018] \\
    SPSL             & .602 & $-$.030 [$-$.042, $-$.017] & $-$.006 [$-$.014, +.002] & $-$.001 [$-$.009, +.005] \\
    Xception         & .583 & $-$.023 [$-$.031, $-$.010] & $-$.003 [$-$.010, +.008] & +.008 [+.001, +.018] \\
    EffNet-B4        & .583 & $-$.047 [$-$.063, $-$.032] & $-$.041 [$-$.057, $-$.027] & $-$.006 [$-$.019, +.007] \\
    AltFreezing      & .577 & $-$.004 [$-$.013, +.005] & $-$.009 [$-$.021, +.002] & +.012 [+.001, +.022] \\
    AIGVDet          & .577 & +.098 [+.070, +.144] & +.219 [+.162, +.311] & +.130 [+.070, +.195] \\
    CORE             & .553 & $-$.013 [$-$.024, $-$.004] & +.009 [+.002, +.016] & +.006 [$-$.000, +.012] \\
    SRM              & .549 & $-$.018 [$-$.024, $-$.012] & +.002 [$-$.004, +.009] & +.004 [$-$.001, +.012] \\
    F3Net            & .547 & $-$.031 [$-$.039, $-$.022] & $-$.017 [$-$.024, $-$.009] & $-$.002 [$-$.007, +.002] \\
    RECCE            & .543 & $-$.028 [$-$.039, $-$.017] & $-$.011 [$-$.019, $-$.004] & +.004 [$-$.005, +.014] \\
    AIGVDet-rgb      & .536 & +.135 [+.108, +.180] & +.235 [+.182, +.335] & +.180 [+.132, +.243] \\
    LAA-Net          & .520 & $-$.013 [$-$.031, +.001] & $-$.037 [$-$.071, $-$.010] & +.007 [$-$.011, +.024] \\
    D3               & .484 & +.002 [$-$.003, +.007] & +.012 [$-$.002, +.025] & +.006 [$-$.001, +.012] \\
    MM-Det           & .479 & +.105 [+.083, +.129] & $-$.007 [$-$.072, +.044] & $-$.017 [$-$.076, +.046] \\
    AEROBLADE        & .478 & $-$.104 [$-$.167, $-$.064] & $-$.103 [$-$.177, $-$.036] & $-$.035 [$-$.069, $-$.012] \\
    D3-CLIP16        & .451 & $-$.018 [$-$.044, +.006] & +.014 [$-$.028, +.048] & $-$.018 [$-$.047, +.009] \\
    NPR              & .432 & +.101 [+.084, +.135] & +.022 [$-$.087, +.097] & $-$.057 [$-$.131, $-$.020] \\
    \midrule
    Mean (29)        & -- & +.054 [+.047, +.065] & +.077 [+.067, +.089] & +.059 [+.052, +.066] \\
    Top-4            & -- & +.142 [+.102, +.185] & +.143 [+.106, +.178] & +.181 [+.148, +.211] \\
    \bottomrule
  \end{tabular}}
\end{table}

\paragraph{Removing cues from paste-back outputs.}
\Cref{tab:supp-2x2-pb} applies the reverse of the 2$\times$2 intervention of Sec.~5 to two paste-back methods on the aligned set. The blur is removed by unsharp masking to the sharpness of the real video. The edge is feathered further into the frame underneath. Both methods already feather their paste-back edge: InSwapper blurs its mask, and GHOST-2.0 blends the head with a learned blender. Their seam therefore shows less as an abrupt edge and more as a face that is blurrier than the frame around it. Restoring the sharpness removes this mismatch and lowers Top-4 AUC (0.984 $\to$ 0.947 for InSwapper, 0.953 $\to$ 0.945 for GHOST-2.0). Feathering the edge further does not lower it. On the aligned set, the frame underneath is itself a generated video that holds another head, so feathering blends in foreign content. The boundary direction is therefore a check only. The blur direction carries the result.

\begin{table}[t]
  \centering
  \caption{Removing the boundary and the blur from paste-back outputs: Top-4 AUC / recall (\%) at 1\% FPR. Aligned set, clips per editor in parentheses, 689 real videos, same processing as Tab.~4. Recall indicates direction only.}
  \label{tab:supp-2x2-pb}
  \small\setlength{\tabcolsep}{3pt}
  \begin{tabular}{@{}lcccc@{}}
    \toprule
    Editor & Original & No boundary & No blur & Neither \\
    \midrule
    InSwapper (1,027) & .984 / 63 & .993 / 74 & .947 / 37 & .971 / 49 \\
    GHOST-2.0 (1,004) & .953 / 38 & .968 / 47 & .945 / 33 & .954 / 37 \\
    \bottomrule
  \end{tabular}
\end{table}

\paragraph{Recall of every intervention arm.}
\Cref{tab:supp-arms} gives AUC and recall for every arm of Tab.~4, with the two paste-back references under the same processing. A hard composite alone reaches 0.80--0.97 AUC but only 10--47\% recall. With head blur added, all three editors reach 44--71\% recall, comparable to GHOST-2.0 (38\%) and InSwapper (63\%). Recall on the aligned set is directional (Sec.~3.4). Its intervals are asymmetric because the threshold is re-estimated on 689 real videos in each draw.

\begin{table}[t]
  \centering
  \caption{AUC / recall (\%) at 1\% FPR of every intervention arm (aligned set, Top-4, same processing for all cells including real videos). Soft and hard composites use the same head mask dilated by 9\,px; soft feathers the edge with $\sigma{=}8$\,px.}
  \label{tab:supp-arms}
  \small\setlength{\tabcolsep}{3pt}
  \resizebox{\linewidth}{!}{%
  \begin{tabular}{@{}lccccc@{}}
    \toprule
    Editor & Unmodified & Soft comp. & Hard comp. & Head blur & Hard + blur \\
    \midrule
    VACE-distill & .708 / 2.7 & .745 / 4.0 & .851 / 11.2 & .907 / 25.6 & .976 / 50.3 \\
    UniVideo     & .827 / 10.1 & .917 / 25.9 & .970 / 47.1 & .945 / 39.5 & .993 / 70.8 \\
    DirectSwap   & .620 / 1.4 & .707 / 2.4 & .801 / 9.5 & .892 / 18.3 & .967 / 44.4 \\
    \midrule
    InSwapper (paste-back) & .984 / 63.2 & -- & -- & -- & -- \\
    GHOST-2.0 (paste-back) & .953 / 38.2 & -- & -- & -- & -- \\
    \bottomrule
  \end{tabular}}
\end{table}

\paragraph{Main-set replication.}
\label{sec:supp-replication}
The head-blur intervention replicates on the main set. We use 300 clips per editor, one per identity. Blurring only the head with $\sigma{=}1$ raises Top-4 AUC by 0.260 for VACE-distill, 0.207 for UniVideo and 0.127 for DirectSwap (from 0.608, 0.662 and 0.832). The baselines differ from Tab.~2 because of the clip sample and the extra processing pass.
Detectors respond to a head that is blurrier than its surroundings, not to blur as such. We test this on the 689 real videos of the aligned set, processed as in Tab.~4. Blurring only the head with $\sigma{=}1$ raises the mean Top-4 fake score by 0.221 [0.176, 0.268]. Blurring the whole frame raises it by 0.062 [0.050, 0.073], and blurring only the surroundings by 0.008 [0.004, 0.013].

\paragraph{Clothing and background swap.}
\label{sec:supp-generic}
\Cref{tab:supp-generic} gives all 12 generated-content detectors on the clothing and background tracks (Sec.~4.3). Each value averages the six backbones. Video-level detectors (the AIGVDet, MM-Det and D3 variants) use the three video backbones only. The classical composites are excluded from the averages. They are made by cutting the person out with its segmentation mask and pasting it onto an unrelated scene photograph.

On clothing video, the video-level detectors' higher recall on whole-frame edits also holds in the highest-quality tercile of edits, so failed generations do not explain it. It is partly consistent with dilution: their whole-frame advantage shrinks as the pasted clothing region grows (Spearman $\rho$ between $-0.17$ and $-0.29$). However, more than half of the advantage remains in the largest-area third, so area alone does not explain it.

\begin{table}[t]
  \centering
  \caption{Clothing and background swap (AUC / recall at 1\% FPR, \%), full-frame input, mean over the six backbones (video-level detectors: the three video backbones). HC: hard-composited version; WF: whole-frame version. About 300 clips per backbone, so recall intervals are wide.}
  \label{tab:supp-generic}
  \small\setlength{\tabcolsep}{3pt}
  \begin{tabular}{@{}lcccc@{}}
    \toprule
    & \multicolumn{2}{c}{Clothing} & \multicolumn{2}{c}{Background} \\
    \cmidrule(lr){2-3}\cmidrule(l){4-5}
    Detector & HC & WF & HC & WF \\
    \midrule
    UnivFD       & .867 / 35 & .651 / \phantom{0}8 & .753 / 17 & .683 / 11 \\
    FatFormer    & .905 / 69 & .791 / 32 & .912 / 58 & .830 / 44 \\
    NPR          & .473 / \phantom{0}0 & .648 / \phantom{0}1 & .637 / \phantom{0}2 & .678 / \phantom{0}5 \\
    DRCT-ConvB   & .618 / \phantom{0}4 & .643 / 11 & .453 / \phantom{0}3 & .600 / 12 \\
    DRCT-CLIP    & .513 / \phantom{0}1 & .446 / \phantom{0}4 & .520 / \phantom{0}1 & .631 / \phantom{0}6 \\
    AEROBLADE    & .455 / \phantom{0}0 & .517 / \phantom{0}0 & .315 / \phantom{0}0 & .482 / \phantom{0}4 \\
    D3           & .442 / \phantom{0}1 & .451 / \phantom{0}1 & .526 / \phantom{0}1 & .516 / \phantom{0}2 \\
    D3-CLIP16    & .511 / \phantom{0}1 & .445 / \phantom{0}1 & .531 / \phantom{0}3 & .478 / \phantom{0}1 \\
    AIGVDet      & .645 / 10 & .865 / 38 & .629 / \phantom{0}2 & .416 / \phantom{0}1 \\
    AIGVDet-flow & .582 / \phantom{0}1 & .797 / \phantom{0}9 & .568 / \phantom{0}1 & .526 / \phantom{0}1 \\
    AIGVDet-rgb  & .745 / 15 & .906 / 37 & .640 / \phantom{0}5 & .392 / \phantom{0}1 \\
    MM-Det       & .642 / \phantom{0}7 & .816 / 20 & .389 / \phantom{0}0 & .503 / \phantom{0}1 \\
    \bottomrule
  \end{tabular}
\end{table}

\section{Human study}
\label{sec:supp-human}
\paragraph{Design.}
The 240 study videos (120 fake, 120 real) and 60 images (30 fake, 30 real) were split into two forms, and each viewer saw one form. A form has 60 real and 60 fake videos cut to 61 frames, 4 attention checks, and 30 images (15 real, 15 fake). Items were shown in random order, and replay was allowed. A viewer was excluded if two or more attention checks failed. This removed one of 22 viewers and left 11 on form A and 10 on form B. Viewers were laypeople without forensic training, so the study measures how ordinary viewers perceive these edits. All gave informed consent (ethics statement in \cref{sec:supp-ethics}). Real items come from the same task: main-set real videos for head and face swaps and same-source real videos for clothing and background swaps. The Top-4 ensemble score is the mean of the four detectors' scores. Intervals in Tab.~3 use a two-way bootstrap over raters and items with 2,000 draws. Agreement between viewers is moderate. Krippendorff's $\alpha$ on the four-level scale is 0.65 [0.54, 0.73] on form A and 0.50 [0.42, 0.57] on form B. Fleiss' $\kappa$ on the binary fake judgment is 0.71 [0.62, 0.78] and 0.48 [0.41, 0.54]. The 95\% intervals come from resampling items.

\paragraph{Per-method results.}
\Cref{tab:supp-human-items} breaks the groups of Tab.~3 down by method, to show whether viewers and detectors fail on the same editors. Both fail on VACE-distill in head- and face-swap mode (AUC 0.52--0.64) and on whole-frame background edits by VACE-1.3B and Loom (0.53--0.62). Elsewhere their failures differ. Viewers separate InSwapper, SimSwap, and DreamID-V from real videos poorly (0.65--0.76), although the Top-4 separate them almost perfectly. Human review therefore does not cover the detectors' blind spots either. For the paste-back methods and DreamID-V, the detector values close to 1 match the full-cell results of \cref{tab:supp-main-pb,tab:supp-main-wf}. The image items do not. The study samples four items per image editor. On them the ensemble reaches 1.00 for Klein and Qwen-Image-Edit. The Top-4 AUCs on their full cells are 0.771 and 0.909 (Tab.~2). The sampled image edits are therefore easier for detectors than the cells they come from, and the last row of Tab.~3 overstates detector AUC. The clothing and background image groups have only one or two items per method, so we do not break them down.

\begin{table}[t]
  \centering
  \caption{Human study per method (both forms together). AUC is computed against the real items of the same task. Human AUC is averaged over raters. Det.\ AUC is the detector on the same items: the Top-4 ensemble for head, face and image edits, and FatFormer on full frames for background and clothing. With 2--7 items per method, per-method values are indicative only.}
  \label{tab:supp-human-items}
  \small\setlength{\tabcolsep}{3pt}
  \begin{tabular}{@{}llrcc@{}}
    \toprule
    Task & Method & Items & Human AUC & Det.\ AUC \\
    \midrule
    Head PB & GHOST-2.0        & 5 & .99 & 1.00 \\
            & HeadSwap     & 4 & .99 & .90 \\
            & REFace       & 5 & .99 & .99 \\
    Head WF & JoyAI        & 7 & .95 & .98 \\
            & Loom         & 7 & .83 & .98 \\
            & UniVideo     & 7 & .72 & .82 \\
            & VACE-distill & 7 & .64 & .52 \\
    \midrule
    Face PB & InSwapper    & 2 & .65 & 1.00 \\
            & SimSwap      & 3 & .76 & 1.00 \\
            & E4S          & 3 & .99 & 1.00 \\
            & IP-Adapter   & 3 & .99 & .99 \\
            & DiffSwap     & 3 & .99 & 1.00 \\
    Face WF & DreamID-V    & 7 & .66 & 1.00 \\
            & VACE-distill & 7 & .58 & .56 \\
    \midrule
    Background HC & VACE-1.3B & 3 & .92 & .87 \\
                  & Loom      & 4 & .97 & 1.00 \\
                  & JoyAI     & 3 & .99 & 1.00 \\
    Background WF & VACE-1.3B & 3 & .56 & .53 \\
                  & Loom      & 3 & .62 & .60 \\
                  & JoyAI     & 4 & .96 & .71 \\
    \midrule
    Clothing HC & VACE-1.3B & 5 & .65 & .71 \\
                & Loom      & 5 & .63 & .89 \\
                & JoyAI     & 5 & .80 & .99 \\
    Clothing WF & VACE-1.3B & 5 & .70 & .90 \\
                & Loom      & 5 & .68 & .49 \\
                & JoyAI     & 5 & .62 & .80 \\
    \midrule
    Image WF & Klein     & 4 & .57 & 1.00 \\
             & OmniGen2  & 4 & .87 & .94 \\
             & Qwen-Image-Edit & 4 & .51 & 1.00 \\
             & Qwen-Image-2.1   & 4 & .75 & .81 \\
    \bottomrule
  \end{tabular}
\end{table}

\section{Mechanism diagnostics}
\label{sec:supp-mech}
The interventions of Sec.~5 add a compositing boundary or head blur to fixed outputs. This section instead measures properties of the outputs themselves and relates them to detection difficulty. All measurements use the aligned set, where each output has a frame-aligned real video. We use 213 clips per editor, at most three per identity (98 identities). Each editor's difficulty is its full-cell Top-4 AUC on the aligned set (\cref{tab:supp-al-wf}).

\paragraph{Output properties.}
\Cref{tab:mech} compares each output with its paired real video. Across the six whole-frame editors, head-region high-frequency energy has the strongest rank correlation with Top-4 AUC among 26 candidate measures ($\rho=-0.83$, CI $[-1.00,-0.39]$; Pearson $r=-0.93$). This association is descriptive, and the low-pass control below qualifies it. Head sharpness follows ($\rho=-0.60$, CI $[-0.94,+0.23]$). Identity restoration is unrelated ($\rho=+0.09$). UniVideo restores the identity least (0.60) and shifts background colour most (15.7). Neither alone shows that its edits failed. With six editors, these correlations are exploratory.

\begin{table}[t]
  \centering
  \caption{Output properties relative to the paired real video (aligned set, 213 clips per editor). Sharp.: head Laplacian-variance log-ratio ($-$: blurrier than real). ID: ArcFace similarity to the real person (the identity to restore), uncalibrated. Bg kept: fraction of outside-head pixels within 3 grey levels of the real video; Bg shift: mean colour shift (0--255).}
  \label{tab:mech}
  \small\setlength{\tabcolsep}{3pt}
  \begin{tabular}{@{}lccccc@{}}
    \toprule
    Editor & AUC & Sharp. & ID & Bg kept & Bg shift \\
    \midrule
    DirectSwap   & .640 & +0.22 & 0.76 & 0.15 & 4.2 \\
    VACE-distill & .760 & +0.72 & 0.75 & 0.32 & 3.5 \\
    UniVideo     & .853 & +0.29 & 0.60 & 0.08 & 15.7 \\
    JoyAI        & .923 & $-$0.35 & 0.71 & 0.20 & 4.9 \\
    Loom         & .947 & $-$0.17 & 0.72 & 0.12 & 11.1 \\
    DreamID-V    & .976 & +0.21 & 0.82 & 0.35 & 3.1 \\
    \midrule
    \textit{InSwapper (PB)} & .987 & $-$0.92 & 0.80 & 0.31 & 5.1 \\
    \textit{GHOST-2.0 (PB)} & .962 & $-$0.72 & 0.56 & 0.19 & 5.4 \\
    \bottomrule
  \end{tabular}
\end{table}

\paragraph{Which frequencies carry the blur cue.}
\Cref{tab:supp-lowpass} compares the head blur of Tab.~4 with a head-only low-pass that removes the same energy above half the Nyquist frequency and nothing below it. The low-pass raises Top-4 AUC by 0.02--0.05, a fifth to a quarter of the blur effect. It raises recall by 2--5 points, against 17--29 for the blur. The two operations remove the same top-band energy: on VACE-distill the log ratio is $-0.50$ for the blur and $-0.52$ for the low-pass. They differ in mid-frequency detail. The Laplacian log ratio is $-1.5$ for the blur and $-1.0$ for the low-pass, because a $\sigma{=}1$ Gaussian also attenuates 0.1--0.25 cycles/px. The cue that detectors use is therefore a loss of mid-to-high-frequency detail in the head, not the highest band alone.

\begin{table}[t]
  \centering
  \caption{Head blur against a head-only low-pass on the aligned set (Top-4, 689 real videos, identity-paired bootstrap). Low-pass: Butterworth, order 8, cutoff 0.25 cycles/px, matched to the $\sigma{=}1$ blur in the energy removed above half the Nyquist frequency. Recall: unmodified $\to$ blur / low-pass, in \% at 1\% FPR, direction only.}
  \label{tab:supp-lowpass}
  \small\setlength{\tabcolsep}{3pt}
  \resizebox{\linewidth}{!}{%
  \begin{tabular}{@{}lcccc@{}}
    \toprule
    Editor & AUC & Blur $\Delta$AUC & Low-pass $\Delta$AUC [95\% CI] & Recall \\
    \midrule
    VACE-distill & .708 & +.199 & +.047 [+.028, +.075] & 2.7 $\to$ 25.6 / 5.0 \\
    UniVideo     & .827 & +.118 & +.022 [+.014, +.031] & 10.1 $\to$ 39.5 / 14.7 \\
    DirectSwap   & .620 & +.272 & +.054 [+.045, +.064] & 1.4 $\to$ 18.3 / 3.6 \\
    \bottomrule
  \end{tabular}}
\end{table}

\paragraph{Region attribution.}
\Cref{tab:supp-region} replaces one region of each output with the paired real pixels, or low-passes the face, and records how GenD-PE's fake probability changes. Low-passing the face of a real video raises its probability from 0.04 to 0.87, which is the same blur response as in Sec.~5. It does the same for the three hardest editors. Pasting real pixels back also raises the probability of the whole-frame editors, because the composite adds a boundary and a sharpness mismatch. This table therefore locates sensitivity, not the evidence in the original output. DreamID-V stays at 0.95 and moves by at most 0.12 under any operation, so region replacement does not reveal what makes it detectable.

\begin{table}[t]
  \centering
  \caption{GenD-PE region attribution (aligned set, 213 clips $\times$ up to 4 frames, same crop as scoring). $P$: fake probability of the original. Other columns: change in $P$ after the operation ($+$: more fake). Face low-pass: face $2\times$ down- and up-sampled; real face / hair / bg: that region replaced by the paired real pixels.}
  \label{tab:supp-region}
  \small\setlength{\tabcolsep}{2pt}
  \begin{tabular}{@{}lccccc@{}}
    \toprule
    & $P$ & Face low-pass & Real face & Real hair & Real bg \\
    \midrule
    Real video   & 0.04 & +0.83 & -- & -- & -- \\
    DirectSwap   & 0.13 & +0.80 & +0.17 & +0.07 & +0.05 \\
    VACE-distill & 0.27 & +0.72 & +0.27 & +0.35 & +0.11 \\
    UniVideo     & 0.36 & +0.61 & +0.35 & +0.31 & +0.33 \\
    JoyAI        & 0.38 & +0.59 & +0.14 & +0.19 & +0.00 \\
    Loom         & 0.47 & +0.52 & +0.14 & +0.23 & +0.13 \\
    DreamID-V    & 0.95 & +0.05 & $-$0.12 & +0.03 & +0.04 \\
    \midrule
    \textit{InSwapper (PB)} & 0.80 & +0.20 & $-$0.10 & +0.09 & $-$0.01 \\
    \textit{GHOST-2.0 (PB)} & 0.67 & +0.31 & +0.03 & +0.07 & $-$0.07 \\
    \bottomrule
  \end{tabular}
\end{table}

\paragraph{Other candidate cues.}
On a main-set sample, a VAE round trip alone changes head-region high-frequency energy by only $-0.05$ to $-0.07$ ($\log_{10}$). Background spectra are unrelated to difficulty. Three editors with the Wan2.1 VAE span 0.62--0.98 AUC, so sharing a decoder does not predict difficulty. On the aligned set, the tested temporal measures show no clear association ($|\rho|\leq 0.49$, all intervals include zero). These diagnostics do not rule out other decoder or temporal cues.

\section{Robustness and identity-based detectors}
\label{sec:supp-robust}
These experiments use zero-shot detectors. Robustness after fine-tuning is in Sec.~6.3. Means are over ten detectors: GenD-PE, VLAForge, GenD, Effort, Forensics Adapter, DFD-FCG, DRCT-ConvB, SRM, SPSL, and Xception.

\paragraph{Resizing.}
We test four resizing operations on four aligned-set cells (287--294 clips each, all 102 identities): $2\times$ Lanczos or bicubic up and down, $512\to256\to512$, and $512\to384\to512$. Each is applied either to fakes only or to real and fake alike. They change the mean AUC by $-0.017$ to $+0.006$ and recall by at most 3.2 points, with no difference between paste-back and whole-frame cells. Only DRCT-ConvB is sensitive to downsampling.

\paragraph{Transcoding.}
\Cref{tab:supp-codec} uses five main-set cells (288--293 clips each) and 788 real videos. When real and fake are transcoded alike (scenario B), AUC and recall fall monotonically and no interval crosses zero. When only fakes are transcoded (scenario A), the mean barely moves, because detector families move in opposite directions. CLIP/ViT detectors and DFD-FCG fall. DRCT-ConvB, SRM and SPSL rise, because they read compression traces as evidence of forgery. Scenario A must therefore be read per detector, not from the mean.

\begin{table*}[t]
  \centering
  \small
\caption{Transcoding with libx264 (mean of ten zero-shot detectors; AUC / recall at 1\% FPR). c0: one extra CRF-17 pass, the baseline for all changes. PB: InSwapper, GHOST-2.0; WF: VACE-distill, UniVideo, DirectSwap.}  \label{tab:supp-codec}
  \begin{tabular}{@{}llccccc@{}}
    \toprule
    Scenario & Group & c0 & CRF 23 & CRF 28 & CRF 33 & CRF 38 \\
    \midrule
    B: real + fake & PB & .811 / 35.4 & .795 / 30.1 & .776 / 24.0 & .753 / 17.1 & .726 / 11.5 \\
    B: real + fake & WF & .645 / \phantom{0}6.4 & .635 / \phantom{0}5.3 & .595 / \phantom{0}3.4 & .550 / \phantom{0}2.3 & .508 / \phantom{0}1.5 \\
    A: fake only & PB & .811 / 35.4 & .809 / 28.6 & .803 / 21.3 & .793 / 16.9 & .807 / 15.5 \\
    A: fake only & WF & .645 / \phantom{0}6.4 & .641 / \phantom{0}5.5 & .608 / \phantom{0}3.2 & .586 / \phantom{0}2.6 & .612 / \phantom{0}2.5 \\
    \bottomrule
  \end{tabular}
\end{table*}

\paragraph{Identity-based detectors.}
ID-Reveal~\cite{cozzolino2021id} and POI~\cite{cozzolino2023audio} compare a video with reference footage of the claimed person. References come from a different video of the same person, and the threshold is set at 1\% FPR on such real pairs. Both detectors then recall only 1--4\% of whole-frame forgeries (\cref{tab:supp-id}). They respond most strongly to a control in which a real video of another person is presented under the claimed identity (AUC 0.957 and 0.945). They largely fail on the aligned set, where the edit restores the original identity. They thus detect identity mismatch, not forgery, and they need reference footage of the person.

\begin{table}[t]
  \centering
  \caption{Identity-based detectors on whole-frame cells of the main set (AUC / recall at 1\% FPR). References come from a different video of the same person. The real side is the 324 real videos of 164 people that have such a reference, so recall intervals are wide. Top-4: the frame detectors' main-set result on the full cell, for comparison.}
  \label{tab:supp-id}
  \small\setlength{\tabcolsep}{3pt}
  \begin{tabular}{@{}lccc@{}}
    \toprule
    Method & ID-Reveal & POI & Top-4 \\
    \midrule
    VACE-distill & .634 / 1.6\% & .536 / 1.2\% & .591 / \phantom{0}1.9\% \\
    DirectSwap   & .743 / 4.1\% & .614 / 1.9\% & .824 / 18.8\% \\
    JoyAI        & .635 / 1.2\% & .530 / 1.2\% & .942 / 36.4\% \\
    DreamID-V    & .639 / 1.5\% & .579 / 1.4\% & .973 / 69.1\% \\
    \bottomrule
  \end{tabular}
\end{table}

\section{Training details and results}
\label{sec:supp-train}

\paragraph{Training setup.}
Training uses 1,195 identities from the DirectSwap~\cite{wang2025directswap} training split, with 150 validation identities, all disjoint from both test sets.
The pool has nine configurations, 7,400 frames each: InSwapper~\cite{haofanwang}, GHOST-2.0~\cite{groshev2022ghost}, SimSwap~\cite{chen2020simswap}, E4S~\cite{liu2023fine}, hard-composited DirectSwap, raw DirectSwap, raw full-step VACE-14B~\cite{jiang2025vace}, VACE-distill and JoyAI~\cite{xiao2026joyai}.
Seven of them (InSwapper, GHOST-2.0, SimSwap, E4S, DirectSwap, VACE-distill, JoyAI) also produce main-set test clips, and we call these methods \emph{seen}. DirectSwap with background preservation shares DirectSwap's generator and also counts as seen.
The other eleven main-set methods are \emph{unseen}: four paste-back (IP-Adapter~\cite{ye2023ip}, HeadSwap~\cite{lesliezhoa}, DiffSwap~\cite{zhao2023diffswap}, REFace~\cite{baliah2025realistic}) and seven whole-frame (UniVideo~\cite{wei2026univideo}, Loom~\cite{wu2026loomvideo}, DreamID-V~\cite{guo2026dreamid} and the four image editors).
Each detector keeps its official recipe at half the official learning rate. It runs through a wrapper that reproduces the scores of the official weights when no fine-tuning is applied. We call this setting \emph{zero-shot}. Thresholds are re-estimated for each trained detector with the same real-video and temporal protocol as its zero-shot evaluation. All reported results use seed 0. With a second seed, Effort reaches 81.1\% and 67.4\% recall on the whole-frame video and unseen groups of Tab.~5, against 80.4\% and 67.0\% with seed 0. GenD-PE reaches 74.0\% and 57.3\%, against 74.6\% and 57.3\%. The gains on the unseen group have 95\% identity-bootstrap intervals of [25.1, 36.1] points for Effort and [8.3, 23.7] for GenD-PE.

\paragraph{Ablation training data.}
The ablation of Tab.~6 draws on three kinds of forgeries built from the training identities, 13,333 frames each. GAN paste-back uses InSwapper and GHOST-2.0. Diffusion hard composite uses DirectSwap and VACE-14B outputs hard-pasted into their sources. Raw diffusion outputs are the same outputs left whole-frame. \emph{All three} combines them, and \emph{+ FF++ replay} adds FF++ FaceSwap forgeries and real videos. The full \noseam recipe replaces this pool with the nine configurations above and also labels VAE round-tripped real videos as real. All runs train for three epochs and use seed 0.

\begin{table}[t]
  \centering
  \caption{Training-data ablation for Effort, complementing Tab.~6:
    AUC / recall (\%) at 1\% FPR on all eight paste-back methods, and AUC on the
    whole-frame, unseen whole-frame and unseen paste-back groups, whose recall is in Tab.~6. Unseen PB: the four paste-back methods absent from every row's training data (IP-Adapter, HeadSwap, DiffSwap, REFace).}
  \label{tab:supp-sseries}
  \small\setlength{\tabcolsep}{3pt}
  \resizebox{\linewidth}{!}{%
  \begin{tabular}{@{}lcccc@{}}
    \toprule
    Training data & Paste-back (8) & WF AUC & Unseen (7) AUC & Unseen PB AUC \\
    \midrule
    Zero-shot               & .974 / 77.9 & .787 & .794 & .972 \\
    DF40 (30 methods)       & .904 / 18.6 & .772 & .735 & .877 \\
    GAN PB                  & .979 / 68.9 & .811 & .840 & .972 \\
    GAN PB + diffusion hard comp. & .978 / 74.0 & .942 & .914 & .974 \\
    Diffusion raw           & .945 / 54.5 & .953 & .926 & .957 \\
    All three               & .967 / 63.8 & .950 & .921 & .962 \\
    \quad + FF++ replay     & .987 / 82.2 & .962 & .936 & .988 \\
    \midrule
    Full \noseam and FF++   & .993 / 87.8 & .971 & .944 & .991 \\
    \bottomrule
  \end{tabular}}
\end{table}

Hard-composited diffusion outputs already raise whole-frame AUC from 0.787 to 0.942, close to the raw outputs (0.953), whereas GAN paste-back alone barely moves it (0.811). Without replay, paste-back recall falls below zero-shot (63.8\% against 77.9\%).

\paragraph{More paste-back methods and diffusion paste-back.}
\Cref{tab:supp-pbcount} varies the paste-back training data of Effort. The budget is fixed at 13,333 fake frames. The number of methods grows from two (InSwapper, GHOST-2.0) to four (plus SimSwap and E4S, all GAN-based) and to six (plus the diffusion-based REFace and DiffSwap). REFace and DiffSwap are generated on the training identities with the pairing and encoding of the other training sets. Recall on the seven unseen whole-frame methods is 24.2\%, 30.6\% and 30.7\%, and on the whole-frame video group 18.2\%, 28.4\% and 30.1\%. Every arm stays below zero-shot (35.8\% and 31.2\%), and the two diffusion paste-back methods add almost nothing. In contrast, adding hard-composited outputs of whole-frame generators reaches 50.5\% and 59.7\%. More paste-back methods do help on paste-back forgeries. IP-Adapter and HeadSwap are the two paste-back methods absent from every row, and recall on them rises from 61.0\% to 67.8\%. Recall on DF40 face swaps rises from 61.5\% to 76.5\%.

Two smaller arms compare GAN and diffusion paste-back data at equal size, 4,444 frames from two methods each. Diffusion paste-back training gives 37.9\% whole-frame recall against 30.3\% for GAN paste-back. On the unseen group it gives 37.1\% against 35.2\%, a difference no larger than the seed-to-seed variation of Effort. Diffusion paste-back data thus transfers somewhat better than GAN paste-back data, but both arms remain near zero-shot and far below training on whole-frame content. With the same two GAN methods, whole-frame recall is 30.3\% at 4,444 frames and 18.2\% at 13,333. The two small arms should therefore be compared with each other, not with the larger ones. All arms are single runs. The two-method row at 13,333 frames uses the main-set (P2) groups only, whereas the GAN PB row of Tab.~6 also includes aligned-set (P1) paste-back clips. These clips are composited onto VACE-14B-inpainted inputs and carry generation traces over the whole frame. This is consistent with that row's higher whole-frame recall (20.1\% against 18.2\%, and 27.7\% against 24.2\% on the unseen group). The two-, four- and six-method rows all use P2 only and are directly comparable.

\begin{table}[t]
  \centering
  \caption{Paste-back training data for Effort (seed 0, recall in \% at 1\% FPR). Frames: fake training frames. GAN PB, two methods: InSwapper and GHOST-2.0; four: plus SimSwap and E4S; six: plus the diffusion-based REFace and DiffSwap. Diffusion PB: REFace and DiffSwap. Unseen PB (2): IP-Adapter and HeadSwap, absent from every row. The other columns are as in Tab.~6. $^\dagger$Plus FF++.}
  \label{tab:supp-pbcount}
  \small\setlength{\tabcolsep}{3pt}
  \resizebox{\linewidth}{!}{%
  \begin{tabular}{@{}lrcccc@{}}
    \toprule
    Training data & Frames & Whole-frame & Unseen (7) & Unseen PB (2) & DF40 FS \\
    \midrule
    Zero-shot                     & --     & 31.2 & 35.8 & 66.0 & 67.9 \\
    \midrule
    GAN PB, two methods           & 13,333 & 18.2 & 24.2 & 61.0 & 61.5 \\
    GAN PB, four methods          & 13,333 & 28.4 & 30.6 & 67.0 & 74.1 \\
    PB, six methods               & 13,333 & 30.1 & 30.7 & 67.8 & 76.5 \\
    \midrule
    GAN PB, two methods           & 4,444  & 30.3 & 35.2 & 71.6 & 69.3 \\
    Diffusion PB, two methods     & 4,444  & 37.9 & 37.1 & 74.7 & 71.8 \\
    \midrule
    GAN PB + diffusion hard comp. & 26,666 & 59.7 & 50.5 & 71.9 & 62.7 \\
    Full \noseam and FF++         & 66,600$^\dagger$ & 80.4 & 67.0 & 86.0 & 78.8 \\
    \bottomrule
  \end{tabular}}
\end{table}

\paragraph{Forgetting.}
Training on all three data types without replay also lowers DF40 face-swap recall for Forensics Adapter (62.1\% $\to$ 45.4\%) and SBI (35.9\% $\to$ 8.8\%). The loss is mostly in the low-FPR region, since their AUC drops by only 0.03 and 0.13. GenD-PE, which tunes only LayerNorm, barely forgets (74.8\% $\to$ 73.8\%). NPR's original cue for entire-face synthesis collapses (AUC 0.979 $\to$ 0.604 on DF40 EFS) and is not restored by replay.

\paragraph{DF40 training.}
DF40 holds 40 methods. We use its official training split, which has 30: nine face-swap, twelve reenactment and nine entire-face-synthesis methods, with no face-editing data. DF40 contains no whole-frame identity swap. Trained on these 30 methods with the identical recipe, Effort reaches 8.4\% whole-frame recall and GenD-PE 20.2\%, below their zero-shot 31.2\% and 28.5\%. These models fit DF40's FF++ domain and fail outside it. On DF40's own test set, Effort trained on DF40 recalls 99.2\% of face swaps, 100\% of reenactments and 100\% of entire-face syntheses in the FF++ domain. In the Celeb-DF domain it recalls 13.2\%, 14.6\% and 1.3\%, below its zero-shot 67.6\%, 18.9\% and 65.6\% (two-seed means). GenD-PE falls to 19.5\% and 0.4\% on Celeb-DF face swaps and entire-face syntheses. Effort's paste-back AUC on \noseam also falls, from 0.974 to 0.904 (\cref{tab:supp-sseries}), so the loss is not a threshold effect. DF40 training also raises the scores of real videos. GenD-PE's mean fake probability on the 2,470 core real videos is 0.31 after DF40 training, against 0.19 after \noseam training. Effort's mean fake probability on all 10,051 real videos is 0.82, against 0.13 (seed 0). The DF40 row of Tab.~6 therefore combines a domain shift with the missing pipeline, whereas the rows trained on \noseam's own data hold the domain fixed. Restricting DF40 training to its 21 reenactment and entire-face-synthesis methods, which generate whole images, does not help either.

\paragraph{Configuration hold-out.}
\Cref{tab:supp-holdout} gives the per-configuration values behind Fig.~5b. Seed-to-seed variation is $\leq$1.9 points for Effort and $\leq$1 for GenD-PE, well below their changes. For DFD-FCG it is 2.6--8.2 points, of the same order as its changes. Hard-composited DirectSwap and full-step VACE-14B have no main-set cell. On the aligned set, holding them out changes recall by $+1.5$ / $-3.1$ and $-6.7$ / $-11.3$ points for Effort / GenD-PE. Holding out any one configuration changes scores on the never-seen methods very little (AUC typically $\pm$0.01, up to $\pm$0.04 for UniVideo and Qwen-Image-2.1).

\begin{table}[t]
  \centering
  \caption{Configuration hold-out (seed 0): change in recall (points) / AUC on the held-out configuration's main-set cell, relative to the model trained on all nine configurations.}
  \label{tab:supp-holdout}
  \small\setlength{\tabcolsep}{2.5pt}
  \resizebox{\linewidth}{!}{%
  \begin{tabular}{@{}llccc@{}}
    \toprule
    Held out & Type & Effort & GenD-PE & DFD-FCG \\
    \midrule
    InSwapper    & PB & $-$32.6 / $-$.051 & $-$20.2 / $-$.021 & $-$9.5 / $-$.089 \\
    GHOST-2.0        & PB & $-$4.2 / $-$.001  & $-$1.2 / .000     & $-$13.9 / $-$.022 \\
    SimSwap      & PB & $-$15.5 / $-$.016 & $-$17.9 / $-$.025 & $-$8.9 / $-$.022 \\
    E4S          & PB & $-$0.1 / .000     & $-$1.0 / $-$.001  & $-$15.6 / $-$.023 \\
    DirectSwap   & WF & $-$12.5 / $-$.009 & $-$14.1 / $-$.009 & $-$8.8 / $-$.045 \\
    JoyAI        & WF & $-$11.7 / $-$.008 & $-$5.0 / $-$.002  & $-$13.6 / $-$.023 \\
    VACE-distill & WF & $-$32.2 / $-$.034 & $-$25.5 / $-$.037 & $-$7.6 / $-$.164 \\
    \bottomrule
  \end{tabular}}
\end{table}

\paragraph{Never-seen methods.}
\Cref{tab:supp-unseen} lists every method never used for training. The first seven make up the ``Unseen'' average of Tab.~5.

\begin{table*}[t]
  \centering
  \caption{Methods never used for training (AUC / recall at 1\% FPR, zero-shot $\to$ fine-tuned). Image editors are scored against 2,470 real frames. Zero-shot and fine-tuned recall use one scoring protocol, so UniVideo's zero-shot recall differs slightly from \cref{tab:supp-main-wf}.}
  \label{tab:supp-unseen}
  \small\setlength{\tabcolsep}{2.5pt}
  \begin{tabular}{@{}llcc@{}}
    \toprule
    Method & Type & Effort & GenD-PE \\
    \midrule
    UniVideo   & WF video & .593 / \phantom{0}5 $\to$ .854 / 42 & .688 / \phantom{0}9 $\to$ .809 / 36 \\
    Loom       & WF video & .938 / 58 $\to$ .974 / 71 & .918 / 33 $\to$ .969 / 68 \\
    DreamID-V  & WF video & .959 / 64 $\to$ .998 / 97 & .994 / 88 $\to$ .999 / 99 \\
    Klein      & Image    & .704 / 16 $\to$ .954 / 64 & .849 / 27 $\to$ .943 / 47 \\
    OmniGen2   & Image    & .909 / 58 $\to$ .982 / 89 & .948 / 58 $\to$ .974 / 66 \\
    Qwen-Image-Edit  & Image    & .847 / 40 $\to$ .950 / 66 & .970 / 64 $\to$ .983 / 70 \\
    Qwen-Image-2.1    & Image    & .612 / 10 $\to$ .897 / 39 & .658 / \phantom{0}2 $\to$ .915 / 16 \\
    \midrule
    IP-Adapter & PB & .942 / 53 $\to$ .990 / 82 & .954 / 43 $\to$ .993 / 87 \\
    HeadSwap   & PB & .977 / 79 $\to$ .995 / 90 & .973 / 61 $\to$ .997 / 96 \\
    DiffSwap   & PB & .985 / 82 $\to$ .985 / 68 & .983 / 63 $\to$ .982 / 71 \\
    REFace     & PB & .984 / 82 $\to$ .997 / 95 & .955 / 49 $\to$ .991 / 88 \\
    \bottomrule
  \end{tabular}
\end{table*}

\paragraph{Decoders of the unseen editors.}
\Cref{tab:supp-decoder} lists the backbone and decoder of each unseen whole-frame editor. The whole-frame configurations of the training pool decode with the Wan2.1 VAE (DirectSwap, VACE-14B, VACE-distill) or with JoyAI's own VAE. The round-tripped real videos add the Hunyuan VAE on the real side only. The transfer does not follow this split. Editors whose decoder is absent from training gain 13 to 48 points of Effort recall. DreamID-V, which shares the Wan2.1 VAE with the pool, gains 33. UniVideo's decoder is seen in training on real videos, labelled real. Re-decoding training fakes through it does not help (below). UniVideo's remaining difficulty is therefore not a missing decoder.

\begin{table}[t]
  \centering
  \caption{Backbone and decoder of the seven unseen whole-frame editors. In training: whether the decoder appears in the training pool, on fakes or on round-tripped real videos. Gain: Effort recall at 1\% FPR, fine-tuned minus zero-shot (points; from \cref{tab:supp-unseen}). $^\S$Wan2.1-architecture VAE with the Wan2.1 encoder and a re-trained decoder. The decoder, which produces the pixels, is not in the training pool.}
  \label{tab:supp-decoder}
  \small\setlength{\tabcolsep}{3pt}
  \resizebox{\linewidth}{!}{%
  \begin{tabular}{@{}llllr@{}}
    \toprule
    Method & Backbone & Decoder & In training & Gain \\
    \midrule
    DreamID-V       & Wan2.1-T2V-1.3B           & Wan2.1 VAE          & fake and real & +33 \\
    UniVideo        & HunyuanVideo + Qwen2.5-VL & Hunyuan VAE         & real only     & +36 \\
    Loom            & Wan2.2-TI2V-5B            & Wan2.2 VAE          & no            & +13 \\
    Klein           & FLUX.2-klein-4B           & FLUX.2 VAE          & no            & +48 \\
    OmniGen2        & --                        & FLUX.1-family VAE   & no            & +31 \\
    Qwen-Image-Edit & --                        & Qwen-Image VAE$^\S$ & no            & +26 \\
    Qwen-Image-2.1  & --                        & new 64-channel VAE  & no            & +29 \\
    \bottomrule
  \end{tabular}}
\end{table}

\paragraph{VAE shortcut.}
Trained on all three data types without VAE round-tripped real videos, Effort and NPR learn that passing through a VAE signals a fake. On 300 main-set real videos, the paired AUC between Wan2.1 round-tripped and original versions rises from 0.536 to 0.672 for Effort and from 0.495 to 0.70 for NPR. Zero-shot detectors, by contrast, rarely flag VAE round trips (1--2\%).

We test the remedy on 800 further main-set real videos passed through five VAEs. Two are seen in training (Wan2.1, Hunyuan) and three are unseen (Wan2.2, FLUX.2 and Qwen-Image). Qwen-Image's decoder is unseen, but its encoder is the Wan2.1 one. The threshold is each model's 1\% FPR point on unprocessed real videos. Adding round-tripped real videos labelled real lowers Effort's false-positive rate only for the seen decoders (Wan2.1 4.3\% $\to$ 3.3\%, Hunyuan 2.8\% $\to$ 1.8\%). It leaves the unseen ones almost unchanged (4.6\% $\to$ 4.4\%, 4.2\% $\to$ 4.1\%, 4.1\% $\to$ 3.8\%). Labelling them fake instead raises false positives on every decoder (5.0--6.2\%) and even on unprocessed real videos (0.7\% $\to$ 1.8\%). The benefit is therefore decoder-specific rather than a general removal of the shortcut.

\paragraph{Decoder augmentation.}
Adding the 7,400 in-pool whole-frame frames re-decoded through the Hunyuan VAE does not help UniVideo ($\Delta$AUC $-0.003$ for Effort, $+0.012$ for GenD-PE).

\section{Limitations}
\label{sec:supp-limitations}
First, \noseam includes no commercial editors. General-purpose commercial editors typically decline identity edits of real people, and dedicated face-swap services are not covered. The gap is therefore measured on open-weight editors, and commercial outputs may differ.

Second, the clothing and background tracks are small: 3,600--3,900 fakes per task against 1,000 and 931 real videos. Their 1\% FPR threshold therefore rests on about ten real videos, and their recall is unstable. These tracks serve only to show that the gap extends beyond the face.

Third, heavy transcoding lowers recall for every detector, on \noseam as on earlier benchmarks~\cite{rossler2019faceforensics++}. At CRF 38, zero-shot detectors fall from 35\% to 12\% on paste-back forgeries, and the trained models fall from 64.7\% to 13.4\% on whole-frame edits. Compression robustness is therefore a separate problem, which augmentation does not solve. For the fine-tuned Effort and GenD-PE of Fig.~5c, libx264 transcoding augmentation recovers 10.0 points of recall at CRF 38. It costs 5.5 points on unprocessed video (mean of the two detectors, seed 0).
Augmenting with several codecs does no better. We measure this for Effort, as a mean of two seeds and relative to the full recipe without transcoding augmentation. It changes recall by $-$1.2 points at CRF 28, $-$8.1 on unprocessed video and $-$4.8 on AV1, a codec absent from training. Likewise, hard editors such as UniVideo stay at 42\% recall even after training.

\section{Data and ethics}
\label{sec:supp-ethics}
\noseam contains edited videos of real people. Source and reference clips come from publicly available datasets released for research use, and test identities are disjoint from all training data. The benchmark will be released for research use only, under a data agreement that forbids redistribution and re-identification and requires deletion on request. We did not seek institutional review board approval for the human study, because participants only rated benchmark videos and images as real or fake and no personal or identifying information was collected. Participation was voluntary, and all participants gave informed consent.

\end{document}